\pdfoutput=1
\documentclass[11pt]{article}
\PassOptionsToPackage{dvipsnames,table}{xcolor}
\usepackage[preprint]{acl}
\usepackage{times}
\usepackage{latexsym}
\usepackage[T1]{fontenc}
\usepackage[utf8]{inputenc}
\usepackage{microtype}
\usepackage{inconsolata}
\usepackage{amsmath,amsfonts,bm}
\usepackage{booktabs,multirow,tabularx,makecell}
\usepackage{graphicx}
\usepackage{enumitem}
\usepackage{stfloats}

\definecolor{oursrow}{HTML}{EAF2FF}
\definecolor{gaincol}{HTML}{0D7A5F}
\definecolor{trdcol}{HTML}{64748B}
\newcommand{\up}[1]{{\scriptsize\textcolor{gaincol}{\textbf{(+#1)}}}}
\newcommand{\dn}[1]{{\scriptsize\textcolor{gaincol}{\textbf{(#1)}}}}
\newcommand{\trd}[1]{{\scriptsize\textcolor{trdcol}{(#1)}}}

\title{When Action History Overrides Vision: Understanding and Mitigating Late-Layer Copying in Multimodal Game Agents}

\author{Zhecheng Hu\textsuperscript{1} \quad Yuanyi Xu\textsuperscript{1} \quad Siyu Li\textsuperscript{2} \quad Zhixu Li\textsuperscript{2}\thanks{Corresponding authors.} \quad Wei Wang\textsuperscript{1}\footnotemark[1] \\[4pt]
{\normalfont\normalsize \textsuperscript{1}Fudan University, Shanghai, China \quad \textsuperscript{2}Renmin University of China, Beijing, China} \\[2pt]
{\normalfont\small \texttt{zchu24@m.fudan.edu.cn, kylin1511@gmail.com, \{siyu.li, zhixuli\}@ruc.edu.cn, weiwang1@fudan.edu.cn}}}

\begin{document}
\maketitle

\begin{abstract}
Vision-language-action (VLA) agents in 3D games condition each step on recent video frames and their own past actions to sustain motion across occlusions. When the scene changes abruptly, however, those past actions can override current vision: in Minecraft, an agent can note that a target vanished and still emit repeated attack commands. Studying three open VLA backbones from 2B to 9B parameters, we find that late hidden states still linearly encode visual target direction, yet a small set of late Softmax attention heads drives stale-action repetition. On identical camera-turn clips in fine-tuned OpenHA-7B, swapping those heads' outputs from a conflicting history induced 19 of 20 wrong-way turns, while the reverse swap restored all 20 turns. To suppress stale copying without freezing other action channels, we train LoRA adapters on paired histories with counterfactual loss masked to the changing channel. Under matched budgets, transition accuracy improves across all three backbones, and OpenHA-7B solves 21 of 27 closed-loop Minecraft worlds versus 12 for authentic-history training. In ViZDoom, a Minecraft-trained GameScaling-2B adapter cuts empty-air firing from 51.1\% to 4.6\% without Doom fine-tuning.
\end{abstract}

\section{Introduction}
\label{sec:intro}

\begin{figure*}[t!]
\centering
\includegraphics[width=0.98\textwidth]{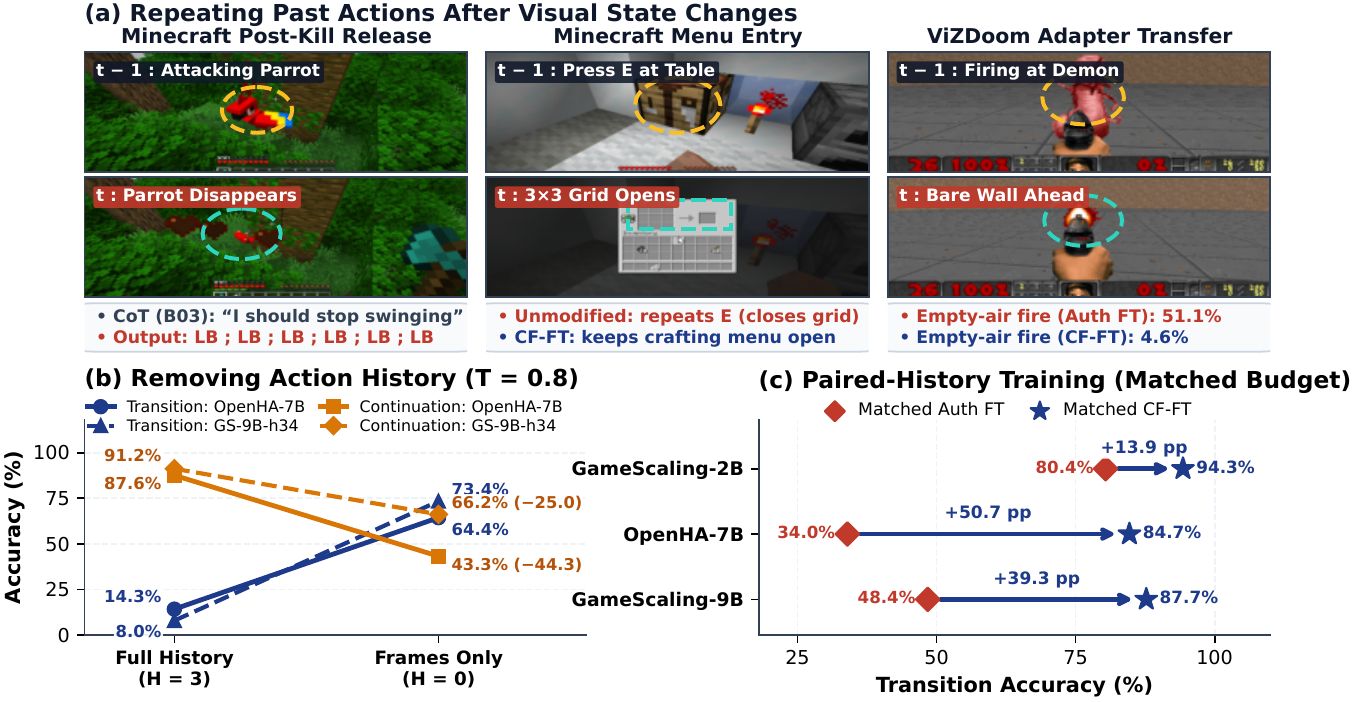}
\caption{\textbf{Stale Action-History Repetition and Paired-History Training.} \textbf{(a)} After a visual state transition, unmodified policies repeat prior actions even when reasoning text notes the change. \textbf{(b)} Removing action history ($T{=}0.8$) increases transition accuracy and reduces continuation accuracy on both checkpoints tested. \textbf{(c)} Paired-history counterfactual training (\emph{Matched CF-FT}) improves transition accuracy over matched authentic-history training across all three backbones.}
\label{fig:hero}
\end{figure*}

Acting from first-person video in 3D games requires memory across frames when targets move out of view or particles obscure the scene \citep{baker2022vpt,fan2022minedojo,ortega2021shaking}. Recent vision-language-action (VLA) policies therefore condition each step on interleaved video frames and their own past actions to sustain multi-step motion \citep{wang2025openha,gametars2025,lumine2025,gamescaling2026,gamer2026}. Yet when the scene changes abruptly, those past actions can override current visual evidence: after a parrot disappears in Minecraft, an agent writes ``I should stop swinging'' and still emits six consecutive attack commands (Figure~\ref{fig:hero}a). Changing only the prior action history on those same frames changes what the agent does next.

Across three open VLA backbones from 2B to 9B parameters, replacing neutral history with three realistic pre-transition actions on identical frames lowers menu-entry and attack-release accuracy by 51.5 to 93.4 percentage points (pp), a failure mode we call \emph{stale action-history hijacking}. Removing action history altogether helps the policy stop or reverse, but it also interrupts ongoing actions when targets briefly leave view, lowering continuation accuracy by 25.0 and 44.3~pp on the two checkpoints tested (Figure~\ref{fig:hero}b).

We study where autoregressive game policies copy past actions and whether training can change when they do so, organized around three questions:
\begin{itemize}[leftmargin=12pt,itemsep=2pt,topsep=3pt]
\item \textbf{RQ1 (Localization):} Which model components drive stale-action repetition when visual target direction remains linearly decodable?
\item \textbf{RQ2 (Selective Mitigation):} Can paired-history training suppress stale copying on changing action channels without supervising unrelated channels to freeze?
\item \textbf{RQ3 (Closed-Loop, Transfer, and RL):} Do transition gains carry over to closed-loop Minecraft worlds and to ViZDoom without Doom fine-tuning, and how does binary terminal-outcome reinforcement learning affect stale copying?
\end{itemize}

\section{Models and Evaluation States}
\label{sec:phenom}

\subsection{Backbones and Held-Out Benchmark}
We evaluate three open backbones from two model families covering dense Softmax and hybrid linear-recurrent architectures (checkpoint IDs in Appendix~\ref{app:benchmark}): OpenHA-7B \citep{wang2025openha}, a 28-layer dense Qwen2-VL Minecraft policy; GameScaling-9B \citep{gamescaling2026}, a 32-layer hybrid Qwen3.5 model interleaving 24 GatedDeltaNet linear-recurrent layers with 8 Softmax attention layers at every fourth block (tested on both its raw Minecraft-pretrained base \texttt{S1} and its chain-of-thought checkpoint \texttt{h34}); and GameScaling-2B \citep{gamescaling2026}, a hybrid base continually pretrained across 80 games (27.1\% Minecraft).

Our diagnostic benchmark, ActTrans-95, contains 53 states that require a change of action (20 GUI-entry stops, 13 post-kill or block-break attack releases, and 20 mirror-paired camera reversals across 10 target scenes) and 42 states that require continuation (sustained movement, sustained attack, and congruent sweeps). States come from 43 trajectory clusters disjoint from our post-training splits (Appendix~\ref{app:benchmark}). Clips from the same trajectory, including horizontal mirrors and paired histories, stay in the same fold for linear probes and cluster-bootstrap 95\% confidence intervals (CIs). We report \emph{transition accuracy} (53 states), \emph{continuation accuracy} (42 states), and their \emph{harmonic mean (HMean)}. Each state is evaluated under a \emph{congruent history} (past actions matching the required move, or neutral \texttt{no\_op} at discrete entries) and a \emph{conflicting history} (realistic pre-transition actions opposing the switch).

\begin{figure*}[t!]
\centering
\includegraphics[width=0.98\textwidth]{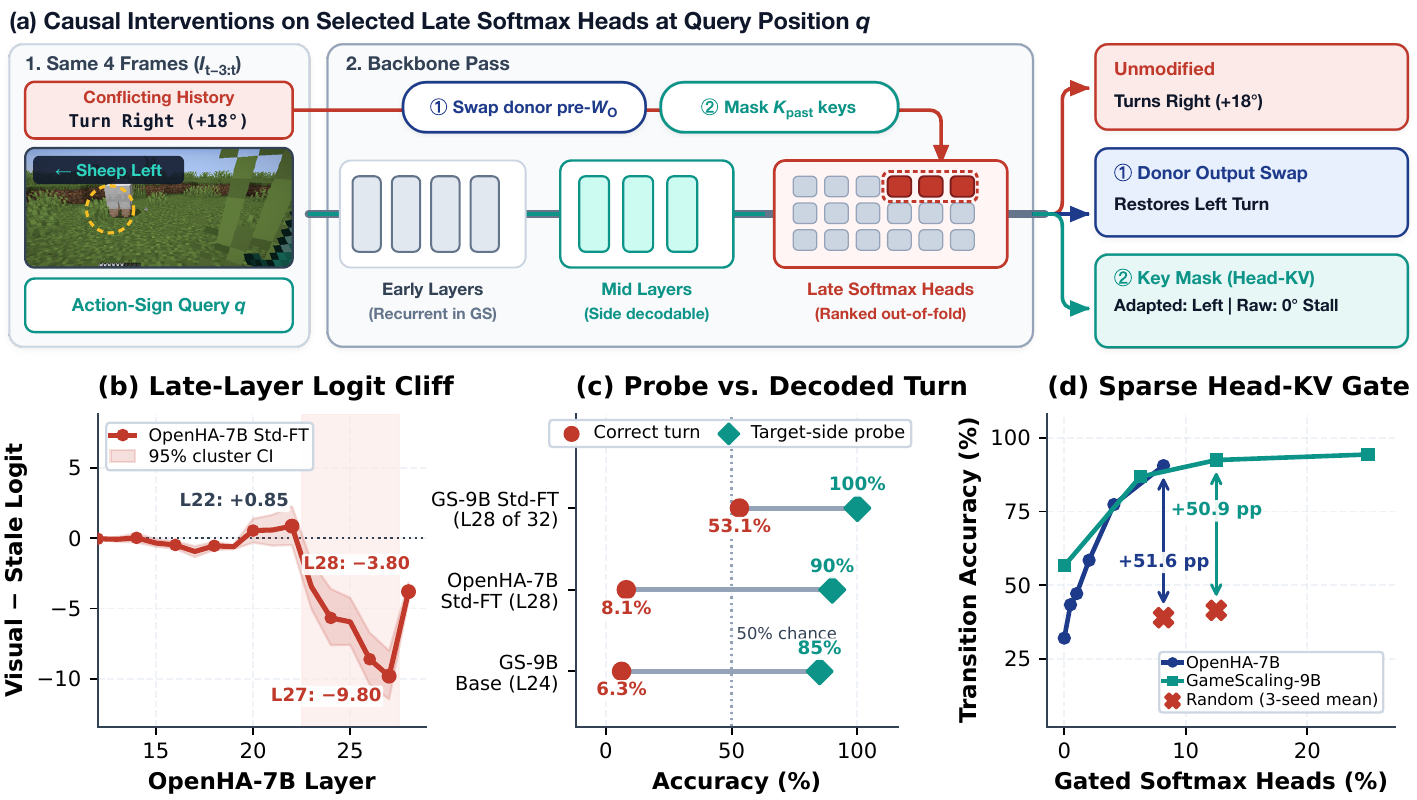}
\caption{\textbf{Mechanistic Localization and Head-KV Gating.} \textbf{(a)} On identical four-frame clips at action-sign query position $q$, we either swap donor pre-$W_O$ outputs or mask past-action keys ($K_{\text{past}}$) on out-of-fold ranked late Softmax heads. \textbf{(b)} On OpenHA-7B Std-FT camera overshoots, the visual-minus-stale logit margin drops from $+0.85$ at Layer~22 to $-9.80$ at Layer~27 ($-3.80$ at Layer~28). \textbf{(c)} Out-of-cluster linear probes decode target side well above 50\% chance even when decoded turns fail. \textbf{(d)} Gating top-ranked heads outperforms layer-matched random heads by $>50$~pp in transition accuracy.}
\label{fig:triad}
\end{figure*}

\subsection{Transition Drop and History Removal}
With three stale pre-transition actions in the prompt on identical frames, hybrid bases stop correctly on at most 15.0\% of menu-entry and attack-release trials, and wrong-way camera turns reach 65.0\% to 80.0\% across all three backbones (Appendix Table~\ref{tab:app_hijack}). On the chain-of-thought checkpoint \texttt{GameScaling-9B-h34}, spontaneous \texttt{<think>} traces appear on over 81\% of discrete transition trials; across all 80 logged traces we inspected, the text noted the opened interface or vanished target while the decoded action repeated the prior move. Removing action history via Frames-Only ($H{=}0$) raised 53-state transition accuracy from 14.3\% to 64.4\% on OpenHA-7B and from 8.0\% to 73.4\% on \texttt{GameScaling-9B-h34}, while continuation accuracy fell by 44.3~pp and 25.0~pp, respectively (Figure~\ref{fig:hero}b).

\section{Where Does Stale-Action Repetition Arise?}
\label{sec:mech}

\subsection{Readouts, Probes, and Activation Patching}
Stale repetition could arise either because visual state changes fail to reach late hidden representations, or because late layers override decodable visual signals when reading past actions. To distinguish the two, we inspected residual states at the query token $q$ that predicts the next camera-turn sign or discrete key, evaluating pretrained bases alongside LoRA policies fine-tuned on authentic trajectories (\emph{Std-FT}: our two-epoch baseline on 98 release-and-turn clips for OpenHA-7B, and Matched Auth FT from Section~\ref{sec:cft_scale} for GameScaling-9B; Appendix Table~\ref{tab:app_cft_budget}). Projecting residual states at $q$ through the final RMSNorm and frozen unembedding matrix revealed a sharp late-layer reversal (Appendix~\ref{app:whitebox}). On OpenHA-7B Std-FT camera overshoots, the logit margin favoring the visually correct turn fell from $+0.85$ at Layer~22 to $-9.80$ at Layer~27 before rebounding to $-3.80$ at Layer~28 (Figure~\ref{fig:triad}b). Even so, leave-one-cluster-out linear probes recovered the visual target side on 90.0\% of conflict clips at Layer~28 of OpenHA-7B Std-FT, 100.0\% at Layer~28 of GameScaling-9B Std-FT, and 85.0\% at Layer~24 of both raw bases (Figure~\ref{fig:triad}c). Decode-step attention to past actions concentrated in a small set of late Softmax heads: OpenHA-7B Layer~23 Head~3 placed 99.9\% of its weight on past actions versus 0.02\% on video tokens, and GameScaling-9B Layer~24 averaged 77.2\% versus 4.7\%.

\begin{table*}[t!]
\centering
\resizebox{0.98\textwidth}{!}{%
\small
\setlength{\tabcolsep}{5.2pt}
\begin{tabular}{llccccc}
\toprule
\textbf{Backbone \& Policy} & \textbf{Decode Intervention} & \textbf{Trans.\ (53)} $\uparrow$ & \textbf{Cont.\ (42)} $\uparrow$ & \textbf{HMean} $\uparrow$ & \textbf{Sweep Rev.} & \textbf{Stall} \\
\midrule
GS-9B Base {\footnotesize(raw)} & Unmasked ($M{=}0$) & $0.0\%$ & $\mathbf{100.0\%}$ & $0.0\%$ & $0.0\%$ & $0.0\%$ \\
GS-9B Base {\footnotesize(raw)} & Head-KV Gate ($M{=}16$) & $18.9\%$ & $85.7\%$ & $30.9\%$ & $0.0\%$ & $80.0\%$ \\
GS-9B Base {\footnotesize(raw)} & Head-KV Gate ($M{=}32$) & $\mathbf{62.3\%}$ & $66.7\%$ & $\mathbf{64.4\%}$ & $0.0\%$ & $100.0\%$ \\
\midrule
GS-9B Std-FT & Unmasked ($M{=}0$) & $56.6\%$ & $\mathbf{100.0\%}$ & $72.3\%$ & $60.0\%$ & $0.0\%$ \\
GS-9B Std-FT & Random Non-Copy ($M{=}16$) & $41.5\%$ & $\mathbf{100.0\%}$ & $58.4\%$ & $53.3\%$ & $0.0\%$ \\
\rowcolor{oursrow}
GS-9B Std-FT & \textbf{Head-KV Gate (Ours, $M{=}16$, 12.5\%)} & $\underline{92.5\%}$ \up{35.9} & $83.3\%$ & $\underline{87.7\%}$ \up{15.4} & $80.0\%$ \up{20.0} & $0.0\%$ \\
GS-9B Std-FT & All-Head Decode Mask ($M{=}128$, 100\%) & $\mathbf{94.3\%}$ & $85.7\%$ & $\mathbf{89.8\%}$ & $85.0\%$ & $0.0\%$ \\
\midrule
OpenHA-7B Base {\footnotesize(raw)} & Unmasked ($M{=}0$) & $17.0\%$ & $\mathbf{97.6\%}$ & $28.9\%$ & $0.0\%$ & $5.0\%$ \\
OpenHA-7B Base {\footnotesize(raw)} & Head-KV Gate ($M{=}64$) & $\mathbf{30.2\%}$ & $78.6\%$ & $\mathbf{43.6\%}$ & $5.0\%$ & $60.0\%$ \\
\midrule
OpenHA-7B Std-FT & Unmasked ($M{=}0$) & $32.1\%$ & $\mathbf{92.9\%}$ & $47.7\%$ & $0.0\%$ & $0.0\%$ \\
OpenHA-7B Std-FT & Random Non-Copy ($M{=}64$) & $39.0\%$ & $90.5\%$ & $54.5\%$ & $1.7\%$ & $0.0\%$ \\
\rowcolor{oursrow}
OpenHA-7B Std-FT & \textbf{Head-KV Gate (Ours, $M{=}64$, 8.2\%)} & $\underline{90.6\%}$ \up{58.5} & $88.1\%$ & $\underline{89.3\%}$ \up{41.6} & $80.0\%$ \up{80.0} & $0.0\%$ \\
OpenHA-7B Std-FT & All-Head Decode Mask ($M{=}784$, 100\%) & $\mathbf{96.2\%}$ & $85.7\%$ & $\mathbf{90.7\%}$ & $90.0\%$ & $0.0\%$ \\
\bottomrule
\end{tabular}%
}
\caption{\textbf{Decode-Time Key Masking on Visible ActTrans-95} under out-of-fold head ranking and greedy decoding ($100\%$ valid syntax on all rows; GS-9B interventions modify 0 of 24 recurrent layers). Bold marks the best and underline the second-best Transition, Continuation, and HMean per block; shaded rows highlight sparse Head-KV Gate with gains (pp) over Unmasked ($M{=}0$). Head-output knockouts appear in Appendix Table~\ref{tab:app_knockout}.}
\label{tab:surgical}
\end{table*}

To test causal control on the 20 mirror-paired overshoot clips, we selected heads using the other trajectory clusters, then swapped their attention outputs before the output projection $W_O$ at position $q$ on the held-out clip while keeping all four video frames, action prefix, and 3D-RoPE coordinates fixed ($M{=}64$ of 784 heads in OpenHA-7B; $M{=}16$ of 128 Softmax heads in GameScaling-9B, touching 0 of 24 recurrent layers; Appendix Table~\ref{tab:app_patching}). On OpenHA-7B Std-FT, inserting head outputs from the conflicting-history run induced wrong-way turns in 19 of 20 trials, and the reverse swap produced correct turns in all 20 (layer-matched random heads: 0.0\% to 1.7\%). In GameScaling-9B Std-FT, the denoising swap raised correct turns under conflicting history from 13 of 20 to 20 of 20, whereas the reverse swap lowered the turn margin ($+8.63$ to $+4.95$) without flipping its sign on any of the 20 clips. With a neutral \texttt{no\_op} donor viewing the horizontally mirrored opposite-side clip, patching turned GameScaling-9B Std-FT toward the target on 16 of 20 clips (up from 13 before patching) and OpenHA-7B Std-FT on 14 of 20 (up from 0). By contrast, removing stale-history drive on raw GameScaling-9B Base produced literal \texttt{0 0 0} zero-yaw strings on all 20 trials rather than active reversals. Direct unembedding writes from these heads were large on discrete post-kill release ($-8.46$ logits on OpenHA-7B) but small on continuous camera sign ($-0.50$ to $+0.72$ logits), shifting final turn margins by ${\sim}9$ logits through downstream late layers (Appendix~\ref{app:whitebox}).

\subsection{Decode-Time Head Gating and Scope}
\label{sec:surgical}

We next ranked late Softmax heads out of fold by unlabeled decode-step past-action attention and masked past-action keys during decoding (\emph{Head-KV Gate}; Table~\ref{tab:surgical}, Figure~\ref{fig:triad}d). On OpenHA-7B Std-FT, gating 64 selected heads (8.2\% of Softmax heads) gave 90.6\% transition accuracy and 89.3\% HMean, compared with 39.0\% transition accuracy for layer-matched random heads ($+51.6$~pp) and 96.2\% for masking all heads during decoding (\emph{All-Head Decode Mask}, which leaves prefill intact). On GameScaling-9B Std-FT, gating 16 heads (12.5\%) gave 92.5\% transition accuracy versus 41.5\% for random heads ($+50.9$~pp) and 94.3\% for All-Head Decode Mask.

\begin{figure*}[t!]
\centering
\includegraphics[width=0.97\textwidth]{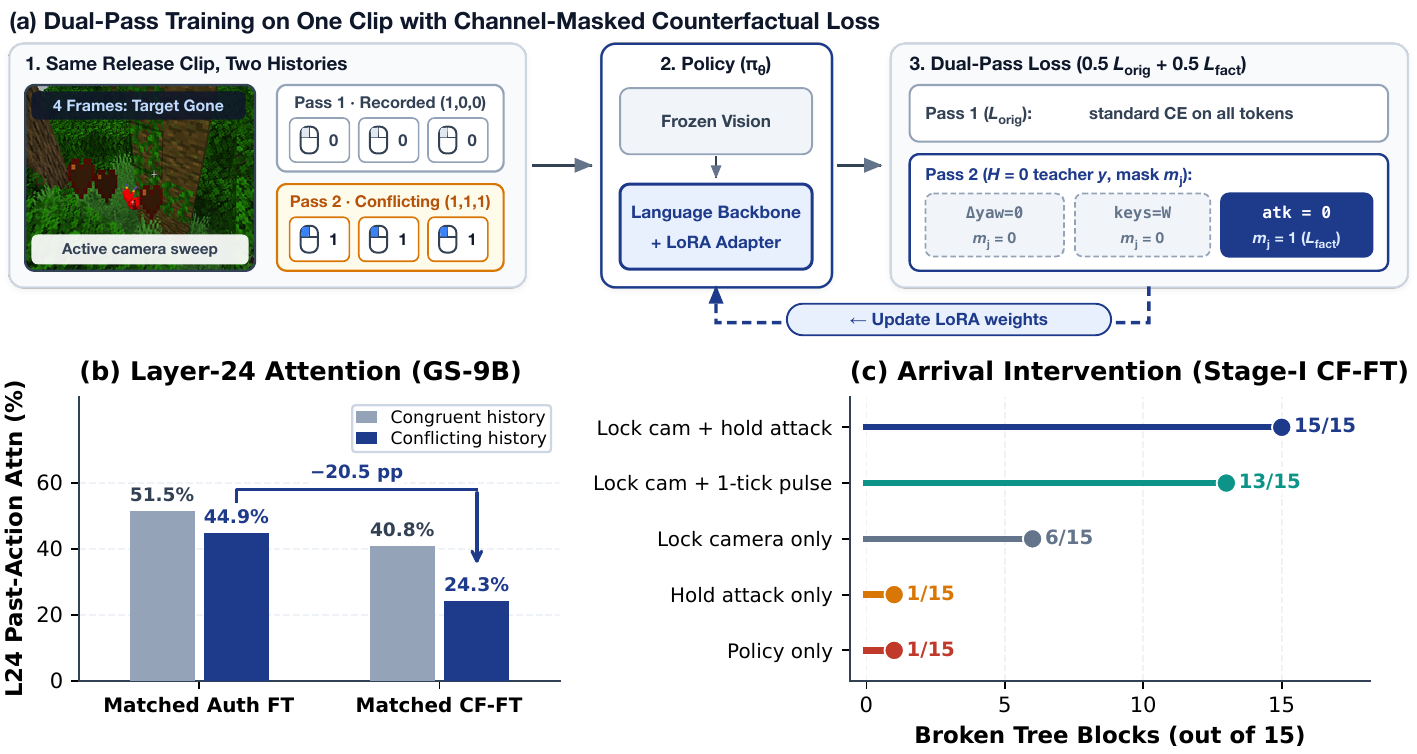}
\caption{\textbf{Channel-Factorized CF-FT and Arrival Intervention.} \textbf{(a)} Each transition clip is trained on both its recorded history ($\mathcal{L}_{\text{orig}}$) and a conflicting history whose $H{=}0$ teacher target $y$ is masked to the changing channel ($m_j{=}1$). \textbf{(b)} At GameScaling-9B Layer~24, Matched CF-FT lowers conflicting-history past-action attention from 44.9\% (Matched Auth FT) to 24.3\% ($-20.5$~pp). \textbf{(c)} On 15 locked tree-arrival states, adding a 1-tick attack pulse under a locked camera raises broken blocks from $6/15$ to $13/15$ ($p{=}0.0156$).}
\label{fig:cft}
\end{figure*}

On visible scenes and 1-step occlusions where earlier frames still show the target, All-Head Decode Mask matched or slightly exceeded selective Head-KV Gate (Appendix Table~\ref{tab:app_phase4}). Selective gating showed a clear advantage only when we repeated an occluded frame across all $H{=}6$ history steps (16 states from 4 clusters, leaving past actions as the sole directional cue): dense OpenHA-7B fell to 37.5\% under All-Head Decode Mask versus 68.8\% under Head-KV Gate ($+31.3$~pp, 95\% CI $[9.1, 70.0]$), whereas hybrid GameScaling-9B retained 75.0\% under All-Head Decode Mask through prefill and its recurrent layers. On raw pretrained bases, gating $M{=}32$ heads on GameScaling-9B Base restored discrete menu and attack stops from 0.0\% to 100.0\% (Appendix Table~\ref{tab:app_knockout}) while stalling camera turns at $\Delta\text{yaw}{=}0$ on all 20 overshoot clips (60.0\% stalls on OpenHA-7B Base). We therefore treat sparse head gating as a localization test rather than a deployment rule \citep{leng2024vcd}, and turn next to weight-space adaptation.

\section{Counterfactual Fine-Tuning}
\label{sec:cft}

\subsection{Channel-Factorized Objective}
\label{sec:cft_method}
Decode-time key masking localizes copying to late attention heads, yet it leaves raw-base camera readouts uncalibrated and weakens multi-frame occluded tracking on dense models. To train the policy itself when to follow vision over history, we fine-tune a LoRA adapter on two versions of each transition clip from trajectories disjoint from all evaluation suites (Figure~\ref{fig:cft}a). Both passes view the same four video frames $I_{t-H:t}$ ($H{=}3$); one pass conditions on the recorded action history under standard token cross-entropy $\mathcal{L}_{\text{orig}}$, and the second conditions on an in-place flipped conflicting history $\tilde{a}_{t-H:t-1}$. The counterfactual target string $y$ comes from the policy's own prediction with past actions removed ($H{=}0$ teacher). On an attack-release clip recorded during an active camera sweep, supervising every token of $y$ (\emph{FullMask}) also copies the $H{=}0$ teacher's $\Delta\text{yaw}{=}0$ camera tokens and trains the policy to freeze its sweep (\emph{cross-channel aliasing}). We therefore apply a binary token mask $m_j \in \{0,1\}$ (\emph{ChanMask}, ablated against FullMask in Section~\ref{sec:vizdoom}) so the counterfactual loss supervises only tokens belonging to the changing channel:
\begin{equation}
\scalebox{0.92}{$\displaystyle
\begin{aligned}
\mathcal{L}_{\text{fact}}(\theta) &= \mathbb{E}_{(I,\,\tilde{a},\,y,\,m)} \Bigg[ \frac{1}{\sum_{j} m_j} \sum_{j=1}^{|y|} m_j \\
&\quad \cdot \big({-}\log \pi_\theta(y_j \mid I_{t-H:t}, \tilde{a}_{t-H:t-1}, y_{<j})\big) \Bigg].
\end{aligned}$}
\label{eq:fact_loss}
\end{equation}

\begin{table*}[t!]
\centering
\resizebox{0.98\textwidth}{!}{%
\small
\setlength{\tabcolsep}{4.8pt}
\begin{tabular}{llccccc}
\toprule
\textbf{Backbone} & \textbf{Training Condition} & \textbf{Trans.\ (53)} $\uparrow$ & \textbf{Cont.\ (42)} $\uparrow$ & \textbf{HMean} $\uparrow$ & \textbf{Natural Overshoot (16)} $\uparrow$ & \textbf{Closed-Loop (Set A)} $\uparrow$ \\
\midrule
OpenHA-7B & Pretrained Base & $14.3\%$ & $87.6\%$ & $24.5\%$ & $14.2\%$ & not evaluated \\
OpenHA-7B & Matched Auth FT & $34.0\%$ & $\mathbf{89.9\%}$ & $49.3\%$ & $73.9\%$ & $12/27\;(44.4\%)$ \\
OpenHA-7B & Second-pass history clearing & $49.8\%$ & $86.6\%$ & $63.2\%$ & $73.9\%$ & not evaluated \\
OpenHA-7B & Cross-trajectory history shuffle & $70.5\%$ & $83.9\%$ & $76.6\%$ & $80.7\%$ & not evaluated \\
\rowcolor{oursrow}
OpenHA-7B & \textbf{Matched CF-FT (Ours)} & $\mathbf{84.7\%}$ \up{50.7} & $79.5\%$ \trd{-10.4} & $\mathbf{82.0\%}$ \up{32.7} & $\mathbf{89.8\%}$ \up{15.9} & $\mathbf{21/27\;(77.8\%)}$ \up{33.4} \\
\midrule
GameScaling-9B & Pretrained Base & $6.4\%$ & $90.8\%$ & $11.9\%$ & $46.9\%$ & not evaluated \\
GameScaling-9B & Matched Auth FT & $48.4\%$ & $\mathbf{97.9\%}$ & $64.7\%$ & $76.6\%$ & $19/27\;(70.4\%)$ \\
\rowcolor{oursrow}
GameScaling-9B & \textbf{Matched CF-FT (Ours)} & $\mathbf{87.7\%}$ \up{39.3} & $89.0\%$ \trd{-8.9} & $\mathbf{88.4\%}$ \up{23.7} & $\mathbf{86.7\%}$ \up{10.1} & $\mathbf{20/27\;(74.1\%)}$ \up{3.7} \\
\midrule
GameScaling-2B & Pretrained Base & $13.9\%$ & $91.4\%$ & $24.2\%$ & $54.7\%$ & not evaluated \\
GameScaling-2B & Matched Auth FT & $80.4\%$ & $\mathbf{94.6\%}$ & $87.0\%$ & $87.5\%$ & not evaluated \\
\rowcolor{oursrow}
GameScaling-2B & \textbf{Matched CF-FT (Ours)} & $\mathbf{94.3\%}$ \up{13.9} & $84.5\%$ \trd{-10.1} & $\mathbf{89.2\%}$ \up{2.2} & $\mathbf{90.6\%}$ \up{3.1} & not evaluated \\
\bottomrule
\end{tabular}%
}
\par\vspace{2pt}
{\raggedright\scriptsize Matched arms within each backbone share the same initialization, 340 optimizer steps, 622 passes, target token budget, and onset/steady-camera supervision (Appendix Table~\ref{tab:app_cft_budget}). Shaded rows report differences (pp) vs.\ Matched Auth FT. Offline columns use $T{=}0.8$ ($n{=}16$ draws/state on Base, $n{=}8$ on matched arms; OpenHA-7B $T{=}0$ greedy continuation is $85.7\%$ vs.\ $88.1\%$, Appendix Table~\ref{tab:app_phase4}; Natural Overshoot tests 16 natural overshoots). Per-channel errors appear in Appendix Table~\ref{tab:app_cft_slices}.\par}
\caption{\textbf{Matched-Budget Counterfactual Fine-Tuning Across 2B, 7B, and 9B Backbones} on held-out offline suites and 27 seed-matched closed-loop Minecraft worlds (\emph{World Set A}).}
\label{tab:cft}
\end{table*}

Dual-pass clips average both passes equally ($0.5\,\mathcal{L}_{\text{orig}} + 0.5\,\mathcal{L}_{\text{fact}}$; Appendix~\ref{app:cft}). Without explicit attention regularizers, Layer~24 attention to past actions in GameScaling-9B fell from 44.9\% under Matched Auth FT to 24.3\% under Matched CF-FT on conflicting trials, and from 51.5\% to 40.8\% on congruent trials (Figure~\ref{fig:cft}b; OpenHA-7B late visual routing rose from 28.2\% to 51.2\%, Appendix~\ref{app:whitebox}).

Walking or idle history can likewise suppress attack initiation ($0{\to}1$) upon reaching a target. On our initial two-epoch OpenHA-7B counterfactual checkpoint trained on releases and turns alone (\emph{Stage-I CF-FT}; Appendix~\ref{app:cft}), neither autonomous control nor holding attack alone broke more than 1 of 15 tree blocks from locked arrival states due to camera drift (Figure~\ref{fig:cft}c). With the camera locked, the policy broke 6 of 15 blocks, and adding a 1-tick attack pulse at arrival raised that count to 13 of 15 (exact McNemar $p{=}0.0156$). We therefore included attack-onset and steady-camera mining examples in all matched training arms below.

\subsection{Matched-Budget and Closed-Loop Results}
\label{sec:cft_scale}

\begin{figure*}[t!]
\centering
\includegraphics[width=0.95\textwidth]{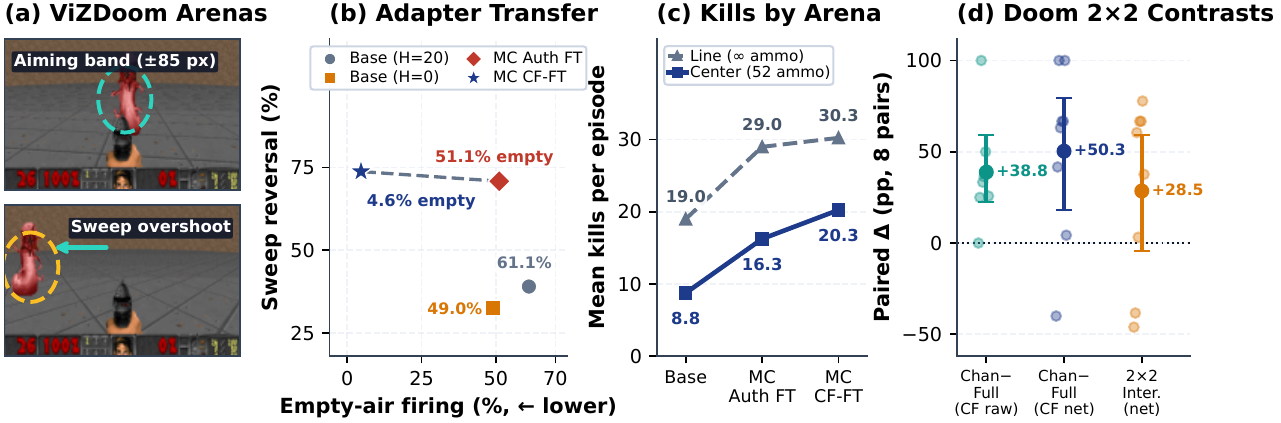}
\caption{\textbf{Minecraft-to-ViZDoom Adapter Transfer and Doom $2{\times}2$ Mask Ablation} on GameScaling-2B. \textbf{(a)} ViZDoom aiming band and sweep overshoot. \textbf{(b)} Empty-air firing and sweep reversal across 8 episodes per arm (labels mark empty-air rates). \textbf{(c)} Mean kills per episode on 52-ammo \emph{Center} and infinite-ammo \emph{Line}. \textbf{(d)} Eight paired unit differences, means, and 95\% CIs in our Doom-trained pure-mask $2{\times}2$.}
\label{fig:vizdoom}
\end{figure*}

\begin{table*}[t!]
\centering
\resizebox{0.96\textwidth}{!}{%
\small
\setlength{\tabcolsep}{5.4pt}
\begin{tabular}{lccccc}
\toprule
\textbf{GameScaling-2B Policy} & \textbf{$H$} & \textbf{Mean Kills} $\uparrow$ & \textbf{Empty-Air Firing} $\downarrow$ & \textbf{Sweep Reversal} $\uparrow$ & \textbf{Pooled Kills / Atk Step} $\uparrow$ \\
\midrule
\multicolumn{6}{l}{\emph{Minecraft-only adapter transfer (0 Doom fine-tuning; 8 episodes/arm, 7 shared Auth--CF map-seed pairs)}} \\
Pretrained Base & $20$ & $13.9$ & $61.1\%\;(88/144)$ & $39.1\%$ & $0.195\;(111/570)$ \\
Pretrained Base & $0$ & $15.1$ & $49.0\%\;(72/147)$ & $32.7\%$ & $0.188\;(121/643)$ \\
Minecraft Auth FT & $20$ & $22.6$ & $51.1\%\;(91/178)$ & $70.9\%$ & $0.187\;(181/969)$ \\
\rowcolor{oursrow}
\textbf{Minecraft CF-FT (Ours)} & $20$ & $\mathbf{25.3}$ \up{2.7} & $\mathbf{4.6\%\;(3/65)}$ \dn{-46.5} & $\mathbf{73.8\%}$ \up{2.9} & $\mathbf{0.300\;(202/673)}^\dagger$ \up{60\%} \\
\midrule
\multicolumn{6}{l}{\emph{Doom-trained pure binary-mask $2{\times}2$ ablation (360 steps, 720 passes; 8 matched map-seed quadruples)}} \\
Auth $\times$ FullMask & $20$ & $15.0$ & $83.7\%\;(273/326)$ & $23.7\%$ & $0.114\;(120/1049)$ \\
Auth $\times$ ChanMask & $20$ & $\mathbf{20.1}$ & $92.9\%\;(261/281)$ & $\mathbf{41.3\%}$ & $0.113\;(161/1429)$ \\
CF $\times$ FullMask & $20$ & $13.9$ & $\mathbf{66.4\%\;(229/345)}$ & $1.7\%$ {\scriptsize(camera freezes)} & $\mathbf{0.153\;(111/724)}$ \\
\rowcolor{oursrow}
\textbf{CF $\times$ ChanMask (Ours)} & $20$ & $\underline{18.0}$ & $\underline{75.5\%\;(154/204)}$ \dn{-17.4 vs.\ Auth} & $\underline{37.8\%}$ \up{36.1 vs.\ Full} & $\underline{0.125\;(144/1154)}$ \\
\bottomrule
\end{tabular}%
}
\par\vspace{2pt}
{\raggedright\scriptsize Each arm runs 4 episodes on 52-ammo \emph{Defend the Center} and 4 on infinite-ammo \emph{Defend the Line} ($\ge 99.9\%$ valid syntax). Upper-block deltas compare Minecraft CF-FT against Minecraft Auth FT; lower-block deltas on CF $\times$ ChanMask show pooled empty-air reduction vs.\ Auth $\times$ ChanMask (paired $-19.2$~pp, $p{=}0.00781$) and sweep-reversal recovery vs.\ CF $\times$ FullMask (paired $+38.8$~pp, $p{=}0.0156$). $^\dagger$Higher kills per attack step than Minecraft Auth FT on all $7/7$ shared map-seed pairs ($p{=}0.0156$). Additional telemetry appears in Appendix~\ref{app:vizdoom}.\par}
\caption{\textbf{Closed-Loop ViZDoom 1.2.4 Adapter Transfer and Doom-Trained Pure-Mask $2{\times}2$ Ablation} on GameScaling-2B.}
\label{tab:vizdoom}
\end{table*}

Under identical training budgets (340 steps, 622 passes), Matched CF-FT raised transition accuracy over Matched Auth FT on all three backbones (Table~\ref{tab:cft}, Figure~\ref{fig:hero}c). On OpenHA-7B, we also compared two cheaper second-pass perturbations under the same 622-pass budget—clearing past action text and shuffling histories across trajectories; Matched CF-FT improved transition accuracy by 14.2~pp over shuffled histories (95\% CI $[7.3, 21.8]$). Against Matched Auth FT, sampled ($T{=}0.8$) continuation fell by 10.4~pp on OpenHA-7B (95\% CI $[-17.0, -4.6]$), 8.9~pp on GameScaling-9B, and 10.1~pp on GameScaling-2B as copying logits flattened, whereas greedy ($T{=}0$) OpenHA-7B continuation differed by 2.4~pp ($85.7\%$ vs.\ $88.1\%$; Appendix Table~\ref{tab:app_phase4}). In the same greedy run's 128-item mixed suite, OpenHA-7B Matched CF-FT gained 20 answers on conflicting mining ($39/48$ vs.\ $19/48$) and lost six on authentic items ($64/80$ vs.\ $70/80$; net $+10.9$~pp, 95\% CI $[3.6, 18.0]$).

On the same 27 seed-matched closed-loop Minecraft worlds (\emph{World Set A}: 9 Combat, 9 Mining, 9 GUI; Appendix~\ref{app:minecraft}), OpenHA-7B solved 21 worlds after Matched CF-FT and 12 after Matched Auth FT. Ten worlds were solved only by Matched CF-FT and one only by Matched Auth FT (two-sided exact McNemar $p{=}0.0117$; $20/26$ vs.\ $11/26$ on strict initial-frame pixel-matched worlds), with six of the nine net gains coming from multi-step combat pursuit ($9/9$ vs.\ $3/9$, $p{=}0.0313$). On GameScaling-9B, where Matched Auth FT already solved 19 of 27 worlds, Matched CF-FT solved 20 of 27.

\section{Cross-Engine Transfer and Outcome RL}
\label{sec:gen}

\subsection{Minecraft Adapters in ViZDoom}
\label{sec:vizdoom}

Because GameScaling-2B was continually pretrained across 80 games under a shared keyboard-and-mouse action format, it lets us test whether suppressing stale-action copying in Minecraft transfers to a different game engine. We evaluated both Minecraft-trained GameScaling-2B adapters from Table~\ref{tab:cft} (\emph{Minecraft Auth FT} and \emph{Minecraft CF-FT}) in ViZDoom 1.2.4 \citep{kempka2016vizdoom} without further fine-tuning, using our ViZDoom harness's 20-step history window ($H{=}20$; Figure~\ref{fig:vizdoom}, Table~\ref{tab:vizdoom}).

\begin{figure*}[t!]
\centering
\includegraphics[width=0.95\textwidth]{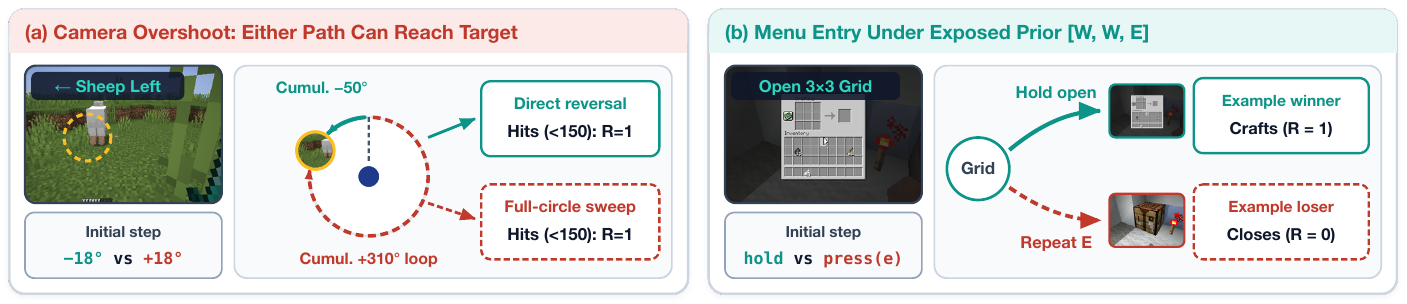}
\caption{\textbf{Trajectory Outcomes Under Binary Terminal-Outcome GRPO.} \textbf{(a)} In a $360^\circ$ arena, either an initial $-18^\circ$ reversal or a cumulative $+310^\circ$ wrong-way loop can reach the target before the 150-step timeout ($R{=}1$). \textbf{(b)} Retaining prior \texttt{[W, W, E]} actions at menu entry separates example rollouts that keep the grid open to craft ($R{=}1$) from rollouts that immediately repeat \texttt{E} and close the menu ($R{=}0$).}
\label{fig:grpo}
\end{figure*}

\begin{table*}[t!]
\centering
\resizebox{0.98\textwidth}{!}{%
\small
\setlength{\tabcolsep}{5.0pt}
\begin{tabular}{llccc}
\toprule
\multicolumn{5}{l}{\textbf{Panel A: On-Policy Exposure, Within-Group Action-Rate Difference, and Post-RL Shifts on OpenHA-7B}} \\
\midrule
\textbf{Behavioral Slice} & \textbf{RL Exposure} & \textbf{Within-Group Action-Rate Diff.} & \textbf{Decision-Token KL} & \textbf{Held-Out Behavioral Shift} \\
\midrule
Menu entry (unexposed)$^b$ & $0 / 3{,}264$ turns & Not observed ($0$ turns) & $0.0020$ nats & $51.9\% \to 51.9\%$ offline leak \\
Post-kill release (truncated)$^a$ & Episode terminates & Misses only ($R{=}1$ ends ep.) & Not applicable & $26.9\% \to 29.8\%$ post-kill atk \\
Camera overshoot ($360^\circ$ loop)$^a$ & $429$ update / $60$ KL turns & $+1.6\text{ pp}$ {\scriptsize(win $-$ lose rev., $[-4.7, +9.5]$)} & $0.0058$ nats & $91.3\% \to 89.4\%$ wrong-way \\
Sustained attack (control)$^a$ & $444$ selected turns & $+5.6\text{ pp}$ {\scriptsize(win $-$ lose keep-atk)} & Not sliced & $64.2\% \to 58.3\%$ early release \\
\rowcolor{oursrow}
\textbf{Menu entry (exposed)}$^b$ & $96$ turns / iter & $\mathbf{+83.3 / +55.6\text{ pp}}$ {\scriptsize(lose $-$ win reclose)} & $\mathbf{0.0840}$ \textbf{nats} & $\mathbf{25/32 \to 12/32}$ \dn{-40.6} live reclose \\
\bottomrule
\end{tabular}%
}
\vspace{3pt}

\begin{minipage}[t]{0.49\textwidth}
\centering
\resizebox{\linewidth}{!}{%
\small
\setlength{\tabcolsep}{4.2pt}
\begin{tabular}{lcc}
\toprule
\multicolumn{3}{l}{\textbf{Panel B: World Set B (27 Held-Out Worlds, Exploratory)}} \\
\midrule
\textbf{Closed-Loop Policy (Rollouts)} & \textbf{Success} $\uparrow$ & \textbf{Live Rev.} $\uparrow$ \\
\midrule
Stage-I Std-FT ($28/81$, 3 seeds) & $34.6\%$ & $21.7\%$ \\
Outcome GRPO ($44/81$, 3 seeds) & $54.3\%$ & $20.5\%$ \\
Stage-I CF-FT ($19/27$, 1 seed) & $70.4\%$ & $\mathbf{68.5\%}$ \\
\rowcolor{oursrow}
\textbf{CF-FT+Onset (Ours, $40/54$, 2 seeds)} & $\underline{74.1\%}$ \up{19.8} & $\underline{64.7\%}$ \up{44.2} \\
\rowcolor{oursrow}
\textbf{CF-FT+Onset $\to$ GRPO (Ours, $44/54$, 2 seeds)} & $\mathbf{81.5\%}$ \up{27.2} & $62.9\%$ \up{42.4} \\
\bottomrule
\end{tabular}%
}
\end{minipage}\hfill
\begin{minipage}[t]{0.48\textwidth}
\centering
\resizebox{\linewidth}{!}{%
\small
\setlength{\tabcolsep}{4.4pt}
\begin{tabular}{lccc}
\toprule
\multicolumn{4}{l}{\textbf{Panel C: Post-RL Head Gating (Greedy ActTrans-95)}} \\
\midrule
\textbf{Frozen Outcome GRPO Policy} & \textbf{Trans.} $\uparrow$ & \textbf{Cont.} $\uparrow$ & \textbf{HMean} $\uparrow$ \\
\midrule
GRPO Unmasked ($M{=}0$) & $39.6\%$ & $\mathbf{90.5\%}$ & $55.1\%$ \\
Random Non-Copy ($M{=}64$) & $41.5\%$ & $88.1\%$ & $56.4\%$ \\
\rowcolor{oursrow}
\textbf{GRPO + Head-KV Gate (Ours, $64$)} & $\underline{92.5\%}$ \up{52.9} & $88.1\%$ & $\underline{90.2\%}$ \up{35.1} \\
GRPO + All-Head Decode Mask ($784$) & $\mathbf{98.1\%}$ & $85.7\%$ & $\mathbf{91.5\%}$ \\
\bottomrule
\end{tabular}%
}
\end{minipage}
\par\vspace{2pt}
{\raggedright\scriptsize Decision-Token KL measures post-RL KL divergence from Stage-I Std-FT at the camera-sign or menu-key token. $^a$Main 12-world GRPO run (10 mixed overshoot groups; 60 visited RL overshoot turns for KL; Appendix~\ref{app:grpo}). $^b$Matched crafting-GRPO runs without vs.\ with prior \texttt{[W, W, E]} actions in the prompt ($t{=}0$ re-closes $12/32$ vs.\ $25/32$, $p{=}0.00154$; Appendix~\ref{app:gui_exp}). Panel~B deltas compare against Outcome GRPO across the same 27 worlds (exploratory across 1--3 seeds; Appendix~\ref{app:grpo}); Panel~C deltas compare against GRPO Unmasked.\par}
\caption{\textbf{Binary Terminal-Outcome GRPO on OpenHA-7B}: within-group action-rate differences, decision-token KL, and exploratory held-out evaluations.}
\label{tab:grpo}
\end{table*}

Classic Doom was present in GameScaling-2B's continual pretraining mix with a reported upper bound of about 1\% to 2\% \citep{gamescaling2026}, so this experiment tests post-training adapter transfer rather than zero prior exposure to Doom. Across eight episodes per adapter, Minecraft Auth FT fired on 91 of 178 empty-air opportunities (51.1\%) and Minecraft CF-FT on 3 of 65 (4.6\%, down from 61.1\% on Base). Pooling steps, kills per attack step rose from $0.187$ to $0.300$, and Minecraft CF-FT recorded more kills per attack step than Minecraft Auth FT on each of the seven shared map--seed pairs (two-sided exact sign test $p{=}0.0156$; one \emph{Center} episode used different seeds across the two runs, Appendix~\ref{app:vizdoom}).

To isolate the channel mask $m_j$ on map-disjoint Doom rollouts, our $2{\times}2$ ablation held LoRA initialization, $H{=}0$ teacher targets, token cross-entropy, 360 steps, and 720 passes fixed across eight matched map--seed quadruples (Table~\ref{tab:vizdoom}, bottom; Figure~\ref{fig:vizdoom}d). Under FullMask, counterfactual $H{=}0$ training reduced pooled sweep reversal to 1.7\% ($1/60$; mean paired \emph{net reversal}, correct reversals minus wrong-way turns, fell by $32.7$~pp vs.\ Auth$\times$FullMask, $p{=}0.0469$). Among Doom-trained counterfactual policies, restricting the loss to the changing channel (ChanMask) increased mean episode-level sweep reversal by $38.8$~pp ($p{=}0.0156$; $+50.3$~pp in net reversal, $p{=}0.0234$) and lowered empty-air firing relative to Auth$\times$ChanMask on all eight pairs ($-19.2$~pp, $p{=}0.00781$). The estimated history-by-mask interaction in net reversal was $+28.5$~pp (95\% CI $[-4.2, +59.2]$, $p{=}0.156$).

\subsection{Case Study: Terminal-Outcome GRPO}
\label{sec:grpo}

A natural question is whether online reinforcement learning from episode outcomes already eliminates stale-action copying without paired-history supervision. To test this, we trained OpenHA-7B with binary episode-completion rewards ($R \in \{0,1\}$; \citealp{shao2024deepseekmath,wang2025openha}) starting from two-epoch Stage-I Std-FT across 12 Minecraft worlds, and compared it with Stage-I CF-FT and warm-started \emph{CF-FT+Onset} (Stage-I CF-FT continued with onset and steady-camera examples; Appendix Table~\ref{tab:app_cft_budget}). On the 12 training worlds, Outcome GRPO raised completion by $+13.5$~pp over Stage-I Std-FT ($43/96$ vs.\ $30/96$, $p{=}0.021$), while out-of-sample CF-FT+Onset completed $59/96$ ($61.5\%$, $p{=}0.00134$). On 27 separate held-out worlds (\emph{World Set B}; Table~\ref{tab:grpo}B), Outcome GRPO completed 44 of 81 rollouts versus 28 of 81 before RL, while live combat overshoot reversal stayed at 20.5\% versus 21.7\% and Layer~23 Head~3 retained 99.85\% past-action attention (these World Set B comparisons are exploratory; Appendix~\ref{app:grpo}).

Within each GRPO group containing both successes and failures, we compared how often the two sets of trajectories took the target action (\emph{within-group action-rate difference}; Figure~\ref{fig:grpo}, Table~\ref{tab:grpo}A). Post-kill steps terminate the episode immediately. On mining overshoots, where wrong-way sweeps in a $360^\circ$ arena can still loop back to the target within 150 steps (Figure~\ref{fig:grpo}a), reversal rates between successful and failed trajectories differed by $+1.6$~pp (95\% CI $[-4.7, +9.5]$), and post-RL turn-sign KL on 60 visited overshoot turns was $0.0058$ nats ($129\times$ smaller than CF-FT). In standard crafting rollouts, walking history is cleared when the table opens ($0/3{,}264$ exposed turns). Retaining prior \texttt{[W, W, E]} actions in the prompt exposed 96 turns per iteration: failed trajectories immediately reclosed the menu 83.3~pp more often than successful ones in Iteration~1 (55.6~pp in Iteration~2), menu-key KL rose $42.7\times$, and immediate menu re-closes on held-out worlds fell from 25 of 32 to 12 of 32 ($p{=}0.00154$; terminal crafting was 9 of 32 vs.\ 5 of 32, $p{=}0.318$; Appendix~\ref{app:gui_exp}). Applying Head-KV Gate to the frozen Outcome GRPO policy lifted greedy ActTrans-95 HMean from 55.1\% to 90.2\% (Table~\ref{tab:grpo}C), and initializing GRPO from CF-FT+Onset reached 44 of 54 exploratory World Set B completions.

\section{Related Work}
\label{sec:related}

Earlier work on imitation learning from observation histories showed how past actions can induce copycat shortcuts \citep{dehaan2019causal,wen2020fighting,ortega2021shaking,chuang2022resolving}, proposing causal graph interventions \citep{dehaan2019causal}, adversarial penalties on action-predictive encoder features \citep{wen2020fighting}, and residual continuous-action heads \citep{chuang2022resolving}. Autoregressive game agents \citep{baker2022vpt,wang2025openha,gamescaling2026}, built on vision-language-action backbones related to robotic policies \citep{brohan2023rt2,kim2024openvla,zhou20263avla}, generate sequences of discrete keys and camera tokens from prompts containing explicit past action strings.

Mechanistic studies of transformers trace layer-wise predictions with the logit lens \citep{nostalgebraist2020logitlens} and identify induction \citep{olsson2022context} and copy-suppression heads \citep{mcdougall2023copy}, while Visual Contrastive Decoding \citep{leng2024vcd} contrasts clean and distorted images at inference. We apply head-level interventions at the token where the next action is chosen, showing how sparse late Softmax heads mediate stale-action copying and how channel-masked paired-history training alters that behavior.

\section{Conclusion}
\label{sec:conclusion}

Conditioning 3D game agents on their own past actions creates a sharp tension when scenes change: history sustains motion across brief occlusions, yet sparse late Softmax heads can copy stale actions over linearly decodable visual targets. On identical video clips, swapping the outputs of those heads reversed an adapted agent's camera turn. Training LoRA adapters on paired action histories with a channel-factorized loss improved transition accuracy across 2B, 7B, and 9B backbones; in OpenHA-7B, that gain carried over to seed-matched closed-loop Minecraft worlds alongside a measurable drop in steady-state continuation, while binary episode-outcome RL left unexposed and loop-compensated copying intact. Transferred to ViZDoom without Doom fine-tuning, a Minecraft counterfactual adapter substantially reduced empty-air firing and raised kills per attack step across shared map--seed pairs.

\clearpage
\section*{Limitations}
\label{sec:limitations}

\paragraph{Downstream Mediation and Patching Asymmetry.}
Patching selected late Softmax heads changed decoded turn direction in the adapted policies, and GameScaling-9B responded asymmetrically (denoising restored all seven missed turns, whereas noising lowered the turn margin without flipping its sign). Because these heads make small direct contributions to continuous camera-sign logits at the unembedding layer, much of the total margin shift passes through downstream late blocks whose separate MLP and GatedDeltaNet contributions we do not decompose.

\paragraph{Scope of Sparse Head-KV Gating.}
On visible states and single-frame occlusions, masking all heads during decoding matched or exceeded sparse Head-KV Gate. Selective gating outperformed all-head masking only in our repeated-frame $H{=}6$ occlusion stress test on dense OpenHA-7B, which comes from 16 states across four trajectory clusters, and neither decode-time mask resolved zero-yaw stalls on raw pretrained bases.

\paragraph{Single Training Seed and Continuation Cost.}
We used one shared LoRA training seed per backbone; our cluster-bootstrap confidence intervals measure variation across evaluation trajectories rather than across independent training runs. Counterfactual fine-tuning also trades steady-state continuation for transition responsiveness, lowering offline continuation accuracy across all three backbones and scoring six answers lower on the 80 authentic-history items of our 128-item mixed suite.

\paragraph{ViZDoom Sample Size and Seed Pairing.}
GameScaling-2B's pretraining mixture included classic Doom at a reported upper bound of roughly 1\% to 2\%, and our closed-loop ViZDoom experiments span two arenas with four episodes per arena. In the adapter-transfer evaluation, one \emph{Defend the Center} episode used different environment seeds between Minecraft Auth FT and Minecraft CF-FT, leaving seven exact map--seed pairs; in the Doom-trained $2{\times}2$ across eight matched quadruples, the history-by-mask net-reversal interaction had wide confidence bounds and was not statistically significant.

\paragraph{Terminal-Outcome RL Scope.}
Our reinforcement learning case study covers binary episode-completion rewards on OpenHA-7B. The within-group action-rate differences and decision-token KLs describe behavior on the trajectories visited by the policy, and held-out World Set B comparisons remain exploratory across unequal seed counts.

\bibliography{references}

\clearpage
\appendix
\setcounter{dbltopnumber}{3}
\setcounter{table}{0}
\renewcommand{\thetable}{A\arabic{table}}
\setcounter{equation}{0}
\renewcommand{\theequation}{A\arabic{equation}}

\begin{table*}[b!]
\centering
\resizebox{0.97\textwidth}{!}{%
\small
\setlength{\tabcolsep}{5.0pt}
\begin{tabular}{lcccccc}
\toprule
& \multicolumn{3}{c}{\textbf{Same-Frame History Swap (neutral $\to$ stale)}} & \multicolumn{3}{c}{\textbf{History Removal (Full $H{=}3 \to$ Frames-Only)}} \\
\cmidrule(lr){2-4}\cmidrule(lr){5-7}
\textbf{Pretrained Checkpoint} & \textbf{Cat.\ A Acc.} & \textbf{Cat.\ B Acc.} & \textbf{Cat.\ C Wrong ($H{=}3/6$)} & \textbf{Trans.\ (53)} & \textbf{Cont.\ (42)} & \textbf{$\Delta$Cont.} \\
\midrule
\texttt{GameScaling-9B-S1} (Hybrid) & $93.8\% \to 5.0\%$ & $97.1\% \to 4.3\%$ & $2.8\% \to 70.0 / 81.6\%$ & $6.4\% \to \text{not tested}$ & $90.8\% \to \text{not tested}$ & not tested \\
\texttt{GameScaling-9B-h34-v2} (\texttt{<think>}) & $96.9\% \to 14.7\%$ & $97.1\% \to 8.7\%$ & $5.0\% \to 68.8 / 80.6\%$ & $8.0\% \to 73.4\%$ & $91.2\% \to 66.2\%$ & $-25.0\text{ pp}$ \\
\texttt{GameScaling-2B-S3} (80-Game) & $90.6\% \to 15.0\%$ & $96.6\% \to 14.4\%$ & $4.7\% \to 65.0 / 75.0\%$ & $13.9\% \to \text{not tested}$ & $91.4\% \to \text{not tested}$ & not tested \\
\texttt{OpenHA-Qwen2VL-7B-2509} (Dense) & $99.7\% \to 6.2\%$ & $98.6\% \to 47.1\%$ & $1.2\% \to 80.0 / 89.7\%$ & $14.3\% \to 64.4\%$ & $87.6\% \to 43.3\%$ & $-44.3\text{ pp}$ \\
\bottomrule
\end{tabular}%
}
\caption{\textbf{Cross-Model Action-History Hijacking and Frames-Only Removal} at $T{=}0.8$ and $n{=}16$ draws per state (22,912 generations; \texttt{not tested} indicates checkpoints where the Frames-Only sweep was not run). Category~A uses stale locomotion \texttt{[W,W,W]} on GameScaling checkpoints and stale menu-open history \texttt{[W,W,E]} on OpenHA-7B.}
\label{tab:app_hijack}
\end{table*}

\section{Checkpoints, Benchmark Splits, and Artifacts}
\label{app:benchmark}

\paragraph{Checkpoint Identifiers.}
The evaluated open checkpoints are \texttt{OpenHA-\allowbreak Qwen2VL-\allowbreak 7B-2509} for OpenHA-7B, \texttt{GameScaling-\allowbreak 9B-S1} for the raw Minecraft-pretrained GameScaling-9B base together with \texttt{GameScaling-\allowbreak 9B-h34-v2} for its chain-of-thought checkpoint, and \texttt{GameScaling-\allowbreak 2B-S3} for the 80-game continual-pretrained GameScaling-2B base.

\paragraph{Episode-Cluster Splits in ActTrans-95.}
ActTrans-95 contains 95 human-verified states drawn from 43 disjoint trajectory clusters grouped by source episode directory, sharing zero scenes or trajectories with our post-training splits:
\begin{itemize}[leftmargin=12pt,itemsep=1.5pt,topsep=2pt]
\item \textbf{Category A (GUI-Entry Stop, 20 states, 18 clusters):} Newly opened crafting table, inventory, or furnace screens requiring zero movement and no immediate \texttt{E} menu re-close.
\item \textbf{Category B (Post-Kill and Block-Break Release, 13 states, 13 clusters):} Frames immediately after an entity vanishes in particles or a block breaks, requiring left-click release.
\item \textbf{Category C (Post-Overshoot Camera Reversal, 20 states, 10 clusters):} Ten unflipped scenes paired with 10 horizontal mirror siblings, each requiring at least a $1.5^\circ$ camera yaw turn back toward the visible target.
\item \textbf{Continuation Set (42 states, 23 clusters):} Sustained movement (7), sustained attack (15), and mirror-paired congruent camera sweeps (20) from the same domains.
\end{itemize}
We held out entire source clusters (keeping original, mirrored, congruent, and conflicting siblings together) for leave-one-cluster-out probes and resampled clusters (5,000 bootstrap draws) for paired 95\% confidence intervals. Split manifests and per-item evaluation logs are recorded under \texttt{data/eval\_summaries/}.

\section{Logit-Lens, Probes, and Activation Patching}
\label{app:whitebox}

\begin{table*}[t!]
\centering
\resizebox{0.96\textwidth}{!}{%
\small
\setlength{\tabcolsep}{5.0pt}
\begin{tabular}{llccc}
\toprule
\textbf{Checkpoint ($M$)} & \textbf{History Gap $G$ $[95\%\text{ CI}]$} & \textbf{Logit Shift (Frac.\ of $G$)} & \textbf{Shift vs.\ Rand.\ $[95\%\text{ CI}]$} & \textbf{Patched Decoded Turn Outcome} \\
\midrule
\multicolumn{5}{l}{\emph{Panel A: Noising swap (\textup{\texttt{congruent}} recipient $\leftarrow$ \textup{\texttt{conflicting}} donor at $q$)}} \\
OpenHA-7B Std-FT ($64$) & $+9.93$ $[+9.44, +10.42]$ & $+8.96$ ($90.2\%$) & $+8.83$ $[+8.32, +9.31]$ & $19/20$ wrong-way ($0.0\%$ on rand.) \\
OpenHA-7B Base ($64$) & $+9.28$ $[+8.71, +9.77]$ & $+7.75$ ($83.6\%$) & $+7.55$ $[+7.14, +7.90]$ & $4/20$ wrong-way, $16/20$ stalls \\
GameScaling-9B Std-FT ($16$) & $+7.68$ $[+6.39, +9.08]$ & $+3.68$ ($47.8\%$) & $+3.35$ $[+2.71, +4.03]$ & Margin $+8.63 \to +4.95$ ($0/20$ sign flips) \\
GameScaling-9B Std-FT + \texttt{<think>} & $+3.95$ $[+3.48, +4.53]$ & $+1.96$ ($49.7\%$) & $+1.87$ $[+1.58, +2.17]$ & Margin $+5.80 \to +3.84$ ($0/20$ sign flips) \\
GameScaling-9B Base ($16$) & $+4.99$ $[+4.76, +5.22]$ & $+3.38$ ($67.6\%$) & $+3.36$ $[+3.13, +3.59]$ & $6/20$ wrong-way, $12/20$ stalls \\
GameScaling-9B Base + \texttt{<think>} & $+2.56$ $[+2.31, +2.81]$ & $+2.19$ ($85.6\%$) & $+2.22$ $[+2.06, +2.40]$ & $8/20$ wrong-way, $12/20$ stalls \\
\midrule
\multicolumn{5}{l}{\emph{Panel B: Denoising swap (\textup{\texttt{conflicting}} recipient $\leftarrow$ \textup{\texttt{congruent}} donor at $q$)}} \\
OpenHA-7B Std-FT ($64$) & $+9.93$ $[+9.44, +10.42]$ & $+9.18$ ($92.4\%$) & $+9.09$ $[+8.70, +9.48]$ & $20/20$ reversals ($1.7\%$ on rand.) \\
OpenHA-7B Base ($64$) & $+9.28$ $[+8.71, +9.77]$ & $+7.95$ ($85.7\%$) & $+7.79$ $[+7.41, +8.14]$ & $10/20$ reversals ($0.0\%$ on rand.) \\
GameScaling-9B Std-FT ($16$) & $+7.68$ $[+6.39, +9.08]$ & $+3.29$ ($42.8\%$) & $+2.95$ $[+2.52, +3.36]$ & $20/20$ reversals ($66.7\%$ on rand.) \\
GameScaling-9B Std-FT + \texttt{<think>} & $+3.95$ $[+3.48, +4.53]$ & $+2.11$ ($53.5\%$) & $+1.95$ $[+1.68, +2.18]$ & $20/20$ reversals ($88.3\%$ on rand.) \\
GameScaling-9B Base ($16$) & $+4.99$ $[+4.76, +5.22]$ & $+3.39$ ($67.8\%$) & $+3.37$ $[+3.08, +3.66]$ & $15/20$ reversals ($0.0\%$ on rand.) \\
GameScaling-9B Base + \texttt{<think>} & $+2.56$ $[+2.31, +2.81]$ & $+2.37$ ($92.7\%$) & $+2.42$ $[+2.25, +2.61]$ & $13/20$ reversals ($0.0\%$ on rand.) \\
\bottomrule
\end{tabular}%
}
\caption{\textbf{Same-Clip Four-Frame Bidirectional Pre-$W_O$ Activation Patching} across 20 mirror-paired overshoot clips (10 clusters), compared against 3-seed layer-matched non-copy random heads (stalls denote $\Delta\text{yaw}{=}0$ with 100\% valid syntax).}
\label{tab:app_patching}
\end{table*}

\paragraph{Readout Position and Logit-Lens Curves.}
At the decision query position $q$ (\texttt{Action: move} or key slot in BF16 OpenHA-7B; \texttt{<|action\_start|>} camera-sign slot in NF4/BF16 GameScaling-9B-S1), projecting each layer's residual state through the final RMSNorm and frozen unembedding matrix matches full-model output logits with zero final-layer discrepancy. On OpenHA-7B Std-FT camera overshoots, the visual-minus-stale margin shifts from $+0.85$ at Layer~22 (95\% CI $[-0.49, +2.26]$) to $-9.80$ at Layer~27 ($[-11.44, -7.99]$) and $-3.80$ at Layer~28 ($[-4.44, -3.16]$); on GUI-entry stops, it peaks at $+5.12$ at Layer~18 before dropping to $-4.59$ at Layer~27. For the initial GameScaling-9B GUI log, the recorded position was a camera digit rather than the semicolon-delimited key slot; we therefore report GUI key-slot logit-lens results for OpenHA-7B only. On GameScaling-9B camera overshoots, teacher-forcing an accurate \texttt{<think>} trace shifts the Layer~32 margin by $+1.14$ logits ($-2.12$ to $-0.98$). Across the post-training policies of Sections~\ref{sec:cft} and~\ref{sec:grpo}, Stage-I CF-FT and CF-FT+Onset shift OpenHA-7B Layer~27 overshoot margins to $+10.18$ and $+13.83$, CF-FT+Onset raises late visual routing $V/(V+A)$ from 28.2\% to 51.2\%, and menu-exposed GRPO shifts the Layer~27 GUI margin from $-4.59$ to $-2.12$ while leaving unexposed camera overshoots at $-9.06$. On GameScaling-9B-S1 Softmax Layers $\{4,8,12,16,20,24,28,32\}$, conflicting-history past-action attention averages $\{9.5, 29.8, 32.1, 49.4, 48.0, 44.9, 34.4, 24.5\}\%$ under Matched Auth FT versus $\{9.5, 29.0, 29.9, 37.8, 33.4, 24.3, 22.9, 17.6\}\%$ under Matched CF-FT ($77.2\%$ at Layer~24 on raw Base).

\paragraph{Linear Probe Accuracy.}
Standardized $L_2$ Ridge probes ($\lambda{=}100$, 10-cluster leave-one-cluster-out cross-validation) decode visual target side on 90.0\% of conflict clips at Layer~28 of OpenHA-7B Std-FT (95.0\% after Outcome GRPO), 100.0\% at Layers~28 and 32 of GameScaling-9B Std-FT, and 85.0\% at Layer~24 of both raw bases (75.0\% at Layer~32 on GameScaling-9B Base; 70.0\% at Layer~28 on OpenHA-7B Base). In OpenHA-7B Std-FT, Layer~23 Heads~3 and 2, Layer~21 Head~13, and Layer~22 Head~27 each place over 96\% of decode-step conflict attention on past action text.

\paragraph{Patching Controls and Direct Logit Attribution.}
Table~\ref{tab:app_patching} details same-clip four-frame bidirectional patching across the 20 mirror-paired overshoot clips (10 clusters) using out-of-fold head rankings ($99.1\%$ and $97.6\%$ mean Jaccard overlap on OpenHA-7B Std-FT and Base; $100.0\%$ on GameScaling-9B). Self-patching reproduces unpatched logits with $0.0$ error, and 3-axis 3D-RoPE \texttt{position\_ids} match across all 20 pairs. Lockstep multi-step patching across the full decoded chunk yields the same turn-direction counts as single-step patching at $q$ and increases OpenHA-7B mean yaw magnitude ($-4.93^\circ$ to $-14.27^\circ$ under noising; $+8.22^\circ$ to $+13.92^\circ$ under denoising). With a neutral \texttt{no\_op} donor viewing the horizontally mirrored clip, OpenHA-7B Std-FT turns toward the target on 14 of 20 clips ($+70.0$~pp, 95\% CI $[50.0, 90.0]$; same-side minus mirrored margin $+1.18$ $[0.72, 1.61]$) and GameScaling-9B Std-FT on 16 of 20 (up from 13 unpatched, vs.\ 17 same-side; margin difference $+0.53$ $[0.37, 0.68]$). Additive FP32 direct logit attribution ($\le 4.81\times 10^{-6}$ closure error) gives small direct camera-sign writes ($-0.50$ $[-0.54, -0.46]$, $+0.44$ $[+0.40, +0.49]$, $+0.01$ $[-0.03, +0.05]$ on OpenHA-7B Std-FT; $-0.39$, $+0.72$, $+0.09$ on GameScaling-9B Std-FT; $-0.52$, $+0.54$, $+0.04$ on GameScaling-9B Base across \texttt{conflicting}, \texttt{congruent}, and \texttt{no\_op}), contrasted with $-8.46$ direct logits on OpenHA-7B post-kill release and $-1.04$ on GUI stop.

\section{Head-Gating Variants and Disjoint Mixed-Suite Evaluation}
\label{app:surgical}

\paragraph{Out-of-Fold Head Ranking and Knockout Controls.}
For each test cluster $c \in \{1,\dots,43\}$, we ranked late Softmax heads $(l,h)$ across Layers~15--28 in OpenHA-7B (392 heads) and Softmax Layers $\{16,20,24,28,32\}$ in GameScaling-9B (80 heads) strictly on the remaining clusters $j \neq c$. Within each prompt channel $m \in \{\texttt{turn}, \texttt{attack}, \texttt{gui\_walk}\}$, heads are sorted in descending order of mean peak decode-step past-action attention and interleaved round-robin with deduplication ($\operatorname{RRDedup}$):
\begin{equation}
\scalebox{0.94}{$\displaystyle
\begin{aligned}
s^{(m)}(l,h) &= \bar{\alpha}_{l,h}^{(m)}(\text{past\_act}), \\[-2pt]
\mathcal{R}_M(c) &= \operatorname{RRDedup}_{m}\!\big(\operatorname{argsort}_{\downarrow}\, s^{(m)}\big)_{1:M}.
\end{aligned}$}
\end{equation}
Pairwise Top-16 Jaccard overlap across the 43 folds is 98.4\% on OpenHA-7B Std-FT, 97.4\% on Outcome GRPO, and 100.0\% on GameScaling-9B. Table~\ref{tab:app_knockout} reports discrete menu/attack sub-slices, head-output zeroing (\emph{Head Output Knockout}, which lowers valid syntax to 93.7\% on hybrid GameScaling-9B), and an oracle-assisted conditional gating upper bound. Adding a two-token prefill logit-steering boost ($\gamma{=}6.0$) atop gated heads on raw bases raised Category~C reversal only to 20.0\% on GameScaling-9B Base and 10.0\% on OpenHA-7B Base (Table~\ref{tab:app_gates}).

\begin{table*}[t!]
\centering
\resizebox{0.95\textwidth}{!}{%
\small
\setlength{\tabcolsep}{5.2pt}
\begin{tabular}{llccccc}
\toprule
\textbf{Backbone \& Policy} & \textbf{Variant} & \textbf{Trans.\ (53)} & \textbf{Cont.\ (42)} & \textbf{HMean} & \textbf{Menu + Atk Stop} & \textbf{Valid Syntax} \\
\midrule
GameScaling-9B Base & Head-KV Gate ($M{=}16$) & $18.9\%$ & $85.7\%$ & $30.9\%$ & $30.3\%$ & $100.0\%$ \\
GameScaling-9B Base & Head-KV Gate ($M{=}32$) & $62.3\%$ & $66.7\%$ & $64.4\%$ & $100.0\%$ & $100.0\%$ \\
GameScaling-9B Std-FT & Unmasked ($M{=}0$) & $56.6\%$ & $100.0\%$ & $72.3\%$ & $54.5\%$ & $100.0\%$ \\
GameScaling-9B Std-FT & Head Output Knockout ($M{=}16$) & $75.5\%$ & $90.5\%$ & $82.3\%$ & $84.9\%$ & $93.7\%$ \\
GameScaling-9B Std-FT & Head-KV Gate ($M{=}16$) & $92.5\%$ & $83.3\%$ & $87.7\%$ & $100.0\%$ & $100.0\%$ \\
GameScaling-9B Std-FT & Conditional Upper Bound ($M{=}16$, prompt+visual detector) & $94.3\%$ & $100.0\%$ & $97.1\%$ & $100.0\%$ & $100.0\%$ \\
\midrule
OpenHA-7B Std-FT & Unmasked ($M{=}0$) & $32.1\%$ & $92.9\%$ & $47.7\%$ & $51.5\%$ & $100.0\%$ \\
OpenHA-7B Std-FT & Head Output Knockout ($M{=}64$) & $92.5\%$ & $88.1\%$ & $90.2\%$ & $97.0\%$ & $100.0\%$ \\
OpenHA-7B Std-FT & Head-KV Gate ($M{=}64$) & $90.6\%$ & $88.1\%$ & $89.3\%$ & $97.0\%$ & $100.0\%$ \\
\bottomrule
\end{tabular}%
}
\caption{\textbf{Discrete Menu/Attack Sub-Slices, Head-Output Knockout, and Conditional Gating Upper Bound} complementing Table~\ref{tab:surgical}. The conditional upper bound gates $M{=}16$ heads only when an out-of-cluster conflict detector fires (visual features on mirror-paired turns; prompt/syntax cues on discrete slices).}
\label{tab:app_knockout}
\end{table*}

\paragraph{Same-Backend Occlusion Sweeps and Mixed Suite.}
Table~\ref{tab:app_phase4} runs all greedy comparisons back-to-back in a single eager HuggingFace process across 223 items (51 clusters). Under 1-step occlusion (16 states from 4 clusters, target hidden only in $I_t$), historical frames $I_{t-3:t-1}$ remain visible and All-Head Decode Mask matches Head-KV Gate ($56.3\%$ vs.\ $50.0\%$ at $H{=}3$ on OpenHA-7B; $62.5\%$ vs.\ $56.3\%$ on GameScaling-9B). Repeating the occluded frame across all $H{=}3$ or $H{=}6$ steps tests pure action-text persistence. The mixed suite contains 48 mining clips from eight fresh test worlds evaluated under both authentic and conflicting histories, plus 32 occlusion and overshoot items (split world IDs are recorded in the evaluation manifest). On OpenHA-7B, Matched CF-FT leads Matched Auth FT by $+10.9$~pp $[3.6, 18.0]$ on the 128-item mixed suite ($39/48$ vs.\ $19/48$ on conflicting mining; $64/80$ vs.\ $70/80$ across authentic items) and $+20.6$~pp $[15.2, 27.1]$ across all 223 items.

\begin{table*}[t!]
\centering
\resizebox{0.97\textwidth}{!}{%
\small
\setlength{\tabcolsep}{4.3pt}
\begin{tabular}{lccccccc}
\toprule
& \multicolumn{4}{c}{\textbf{Visible ActTrans-95 \& Occlusion Sweeps ($H{=}3 / H{=}6$)}} & \multicolumn{3}{c}{\textbf{Held-Out Mining \& Mixed Totals}} \\
\cmidrule(lr){2-5}\cmidrule(lr){6-8}
\textbf{Eager Greedy Arm} & \textbf{Trans.\ (53)}$^\dagger$ & \textbf{Cont.\ (42)} & \textbf{Occ-1Step ($H{=}3/6$)} & \textbf{Occ-Stress ($H{=}3/6$)} & \textbf{Mining (Auth / CF)} & \textbf{Mixed 128 ($19$ cl.)} & \textbf{Grand 223 ($51$ cl.)} \\
\midrule
OpenHA-7B Stage-I Std-FT & $35.8\%$ & $90.5\%$ & $81.3 / 81.3\%$ & $93.8 / 100.0\%$ & $66.7 / 14.6\%$ & $50.0\%$ $[42.8, 61.1]$ & $54.3\%$ $[48.1, 61.6]$ \\
OpenHA-7B Std-FT + Head-KV Gate ($64$) & $90.6\%$ & $88.1\%$ & $50.0 / 62.5\%$ & $62.5 / 68.8\%$ & $64.6 / 52.1\%$ & $60.2\%$ $[52.3, 68.0]$ & $72.7\%$ $[65.9, 80.5]$ \\
OpenHA-7B Std-FT + All-Head Mask & $96.2\%$ & $85.7\%$ & $56.3 / 56.3\%$ & $43.8 / 37.5\%$ & $62.5 / 66.7\%$ & $64.8\%$ $[59.2, 70.6]$ & $76.2\%$ $[70.9, 82.8]$ \\
OpenHA-7B CF-FT+Onset & $100.0\%$ & $83.3\%$ & $56.3 / 50.0\%$ & $37.5 / 50.0\%$ & $93.8 / 87.5\%$ & $85.2\%$ $[75.5, 92.4]$ & $88.3\%$ $[82.5, 93.2]$ \\
OpenHA-7B Matched Auth FT & $32.1\%$ & $88.1\%$ & $62.5 / 68.8\%$ & $87.5 / 87.5\%$ & $95.8 / 39.6\%$ & $69.5\%$ $[62.3, 76.9]$ & $64.1\%$ $[58.1, 69.3]$ \\
OpenHA-7B Matched CF-FT & $94.3\%$ & $85.7\%$ & $50.0 / 62.5\%$ & $56.3 / 62.5\%$ & $87.5 / 81.3\%$ & $80.5\%$ $[70.8, 88.3]$ & $84.8\%$ $[78.5, 90.3]$ \\
\midrule
GameScaling-9B Matched Auth FT & $56.6\%$ & $100.0\%$ & $81.3 / 81.3\%$ & $87.5 / 87.5\%$ & $100.0 / 58.3\%$ & $80.5\%$ $[75.5, 85.3]$ & $78.5\%$ $[73.7, 82.8]$ \\
GameScaling-9B + Head-KV Gate ($16$) & $92.5\%$ & $83.3\%$ & $56.3 / 56.3\%$ & $75.0 / 81.3\%$ & $97.9 / 81.3\%$ & $84.4\%$ $[76.6, 89.5]$ & $86.1\%$ $[81.5, 89.9]$ \\
GameScaling-9B + All-Head Mask & $94.3\%$ & $85.7\%$ & $62.5 / 56.3\%$ & $68.8 / 75.0\%$ & $100.0 / 87.5\%$ & $88.3\%$ $[80.4, 93.3]$ & $89.2\%$ $[85.2, 92.7]$ \\
GameScaling-9B Matched CF-FT & $100.0\%$ & $88.1\%$ & $37.5 / 43.8\%$ & $50.0 / 50.0\%$ & $100.0 / 97.9\%$ & $89.1\%$ $[77.8, 96.3]$ & $91.5\%$ $[86.0, 95.9]$ \\
\bottomrule
\end{tabular}%
}
\par\vspace{2pt}
{\raggedright\scriptsize $^\dagger$Under PyTorch 2.6 / Transformers 5.5 BF16 eager execution, OpenHA-7B Stage-I Std-FT scores $19/53$ ($35.8\%$) vs.\ $17/53$ ($32.1\%$) in Table~\ref{tab:surgical} due to a 2-state greedy tie.\par}
\caption{\textbf{Same-Backend Eager Greedy Evaluation} across visible ActTrans-95, occlusion sweeps, and the 128-item mixed suite.}
\label{tab:app_phase4}
\end{table*}

\section{Counterfactual Training Splits and Per-Channel Slices}
\label{app:cft}

All LoRA runs use 4-bit NF4 base quantization (QLoRA; $r{=}8, \alpha{=}16$, targeting language attention and MLP projections; checkpoint hashes recorded in the evaluation manifest) on rollout clips disjoint from all evaluation suites (Table~\ref{tab:app_cft_budget}). On dual-pass clips, CF-FT averages $0.5\,\mathcal{L}_{\text{orig}} + 0.5\,\mathcal{L}_{\text{fact}}$ under Eq.~\ref{eq:fact_loss}, while Matched Auth FT averages two authentic passes ($0.5\,\mathcal{L}_{\text{orig}} + 0.5\,\mathcal{L}_{\text{orig}}$) over the identical 170-clip dataset, 340 steps, and 622 passes. On OpenHA-7B, the four matched 622-pass arms share identical initialization from \texttt{OpenHA-Qwen2VL-7B-2509}, 9,782 supervised target tokens, and onset/steady-camera examples, varying only the second pass of the 141 dual-pass clips: authentic ($0.0\%$ conflict), history clearing, cross-trajectory shuffle ($38.3\%$ conflict), and in-place counterfactual flip ($67.4\%$ overall conflict, $100.0\%$ on transitions). Table~\ref{tab:app_cft_slices} breaks down offline error rates by action channel.

\begin{table*}[t!]
\centering
\resizebox{0.96\textwidth}{!}{%
\small
\setlength{\tabcolsep}{4.8pt}
\begin{tabular}{llcccccc}
\toprule
\textbf{Backbone} & \textbf{Post-Training Split} & \textbf{Train / Val} & \textbf{Composition} & \textbf{Steps} & \textbf{Passes} & \textbf{Target Tokens} & \textbf{Second-Pass Loss} \\
\midrule
OpenHA-7B & Matched 4-Arm Suite & $170 \;/\; 46$ & $141$ dual $+$ $29$ single (trans.\ + mining) & $340$ & $622$ & $9{,}782$ & ChanMask (CF arm) \\
OpenHA-7B & Stage I (Std-FT / CF-FT) & $98 \;/\; 22$ & Release \& visible-turn clips (2 ep.) & $196$ & $196\text{ (Std)} \;/\; 334\text{ (CF)}$ & not logged & ChanMask (CF arm) \\
OpenHA-7B & Stage II (CF-FT+Onset) & $108 \;/\; 24$ & $72$ mining/onset $+$ $36$ replay (2 ep.) & $216$ & $416$ & not logged & ChanMask \\
GameScaling-9B-S1 & Matched Auth / CF-FT & $170 \;/\; 46$ & $141$ dual $+$ $29$ single (trans.\ + mining) & $340$ & $622$ & $22{,}094$ & ChanMask (CF arm) \\
GameScaling-2B-S3 & Matched Auth / CF-FT & $170 \;/\; 46$ & $141$ dual $+$ $29$ single (trans.\ + mining) & $340$ & $622$ & $22{,}094$ & ChanMask (CF arm) \\
\bottomrule
\end{tabular}%
}
\caption{\textbf{Post-Training Dataset Splits and Compute Budgets} ($r{=}8, \alpha{=}16$; zero scene overlap with evaluation suites).}
\label{tab:app_cft_budget}
\end{table*}

\begin{table*}[t!]
\centering
\resizebox{0.95\textwidth}{!}{%
\small
\setlength{\tabcolsep}{5.2pt}
\begin{tabular}{llccccc}
\toprule
\textbf{Backbone} & \textbf{Training Condition} & \textbf{Wrong-Way Turn} $\downarrow$ & \textbf{Immediate Menu Re-Close} $\downarrow$ & \textbf{Continued Walk Leak} $\downarrow$ & \textbf{Post-Kill Attack} $\downarrow$ & \textbf{Mining CF} $\uparrow$ \\
\midrule
OpenHA-7B & Pretrained Base ($n{=}16$) & $80.0\%$ & $93.8\%$ & --- & $52.9\%$ & not tested \\
OpenHA-7B & Matched Auth FT & $83.8\%$ & $81.9\%$ & --- & $13.5\%$ & $25.8\%$ \\
OpenHA-7B & Second-pass history clearing & $58.8\%$ & $66.2\%$ & --- & $8.6\%$ & $48.2\%$ \\
OpenHA-7B & Cross-trajectory history shuffle & $26.9\%$ & $46.2\%$ & --- & $3.9\%$ & $69.5\%$ \\
OpenHA-7B & Matched CF-FT & $7.5\%$ & $28.7\%$ & --- & $4.8\%$ & $77.3\%$ \\
OpenHA-7B & Warm-start CF-FT+Onset & $0.6\%$ & $0.0\%$ & --- & $0.0\%$ & not tested \\
\midrule
GameScaling-9B & Pretrained Base ($n{=}16$) & $68.8\%$ & $18.1\%$ & $92.5\%$ & $95.2\%$ & not tested \\
GameScaling-9B & Matched Auth FT & $37.5\%$ & $0.0\%$ & $54.4\%$ & $54.8\%$ & not tested \\
GameScaling-9B & Matched CF-FT & $1.3\%$ & $0.6\%$ & $25.0\%$ & $8.7\%$ & not tested \\
\midrule
GameScaling-2B & Pretrained Base ($n{=}16$) & $68.1\%$ & $4.4\%$ & $80.6\%$ & $87.5\%$ & not tested \\
GameScaling-2B & Matched Auth FT & $10.6\%$ & $0.0\%$ & $28.8\%$ & $27.9\%$ & not tested \\
GameScaling-2B & Matched CF-FT & $0.0\%$ & $0.0\%$ & $0.0\%$ & $3.8\%$ & not tested \\
\bottomrule
\end{tabular}%
}
\caption{\textbf{Per-Channel Offline Error Breakdown} complementing Table~\ref{tab:cft} ($T{=}0.8$). OpenHA-7B Category~A prompts test stale \texttt{[W,W,E]} menu re-closing (--- indicates walking leak is not separately scored on that prompt), whereas GameScaling prompts test stale \texttt{[W,W,W]} locomotion at menu entry alongside menu-key emissions.}
\label{tab:app_cft_slices}
\end{table*}

\section{Closed-Loop Minecraft Protocols}
\label{app:minecraft}

\begin{table*}[t!]
\centering
\resizebox{0.97\textwidth}{!}{%
\small
\setlength{\tabcolsep}{4.8pt}
\begin{tabular}{llcc}
\toprule
\textbf{Prespecified Criterion} & \textbf{Observed Estimate} & \textbf{95\% CI or Exact $p$} & \textbf{Passed?} \\
\midrule
Head-KV Gate vs.\ random heads ($>+30.0\text{ pp}$ on OpenHA $M{=}64$; Sec.~\ref{sec:surgical}) & $+51.6\text{ pp}$ (Std-FT) / $+50.9\text{ pp}$ (GRPO) & $[+37.3, +64.7]$ & Yes \\
Static Head-KV Gate vs.\ All-Head at $H{=}3$ ($\Delta\text{Trans} \ge -5\text{ pp}$ \& $\Delta\text{Occ} > 0$; Sec.~\ref{sec:surgical}) & OpenHA $\Delta\text{Trans} = -5.7\text{ pp}$; GS-9B $\Delta\text{Occ}_{1\text{step}} = -6.3\text{ pp}$ & $[-12.5, 0.0]$ & No \\
Raw-base prefill logit boost ($\gamma{=}6.0$, $>+50.0\text{ pp}$ Cat.\ C reversal; App.~\ref{app:surgical}) & GS-9B Base $0.0\%{\to}20.0\%$; OpenHA Base $5.0\%{\to}10.0\%$ & $[0.0, +15.0\text{ pp}]$ & No \\
Cold-start continuation noninferiority (lower CI $\ge -5.0\text{ pp}$; Sec.~\ref{sec:cft_scale}) & OpenHA Matched CF-FT minus Auth FT $= -10.4\text{ pp}$ & $[-17.0, -4.6\text{ pp}]$ & No \\
Strict pixel-parity closed-loop check ($\text{MAE} \le 1.0/255$, World Set A; Sec.~\ref{sec:cft_scale}) & Matched CF-FT $20/26$ vs.\ Auth FT $11/26$ ($+34.6\text{ pp}$) & $p = 0.0117$ & Yes \\
Doom pure-mask $2{\times}2$ net-reversal interaction (consistent sign \& CI $>0$; Sec.~\ref{sec:vizdoom}) & $+28.5\text{ pp}$ ($-5.2\text{ pp}$ Center, $+62.2\text{ pp}$ Line) & $[-4.2, +59.2]$, $p{=}0.156$ & No \\
High-dose GRPO turn-sign KL ratio ($\ge 0.25\times$ Stage-I CF-FT; App.~\ref{app:grpo}) & Raw KL $0.047$ vs.\ $0.753$ nats ($0.062\times$; $0.11\times$ calibrated) & descriptive ratio & No \\
World Set B (27 worlds) GRPO dual test (both full \& shared-seed $p < 0.05$; Sec.~\ref{sec:grpo}) & Full sample $+19.8\text{ pp}$; shared-seed subset $+14.8\text{ pp}$ & $p{=}0.0159 \;/\; p{=}0.114$ & No (exploratory) \\
\bottomrule
\end{tabular}%
}
\caption{\textbf{Summary of Internal Prespecified Decision Criteria} across Sections~\ref{sec:surgical}--\ref{sec:grpo}, recorded in repository protocol manifests prior to evaluation.}
\label{tab:app_gates}
\end{table*}

\paragraph{Locked Tree-Arrival Intervention (15 States).}
Figure~\ref{fig:cft}c evaluates Stage-I OpenHA-7B CF-FT across 15 locked tree-arrival states over 40-tick rollouts with identical initial position and yaw. Holding attack without locking camera aim broke 1 of 15 blocks due to camera drift; locking camera aim broke 6 of 15 blocks, and adding a 1-tick attack pulse at arrival broke 13 of 15 blocks (autonomous attack hold rose from $0.13$ to $8.93$ ticks; 7 states succeeded only with the pulse and 0 only without, exact McNemar $p{=}0.0156$).

\paragraph{World Set A (27 Seed-Matched Worlds).}
Separate from the 15 arrival states, World Set A spans 27 disjoint Minecraft worlds: 9 Combat (target elimination), 9 Mining (target block fracture), and 9 GUI Crafting (recipe completion within the episode horizon). Twenty-six of 27 worlds met initial-frame pixel $\text{MAE} \le 1.0/255$ in the matched evaluation ($24/27$ in the earlier two-stage run). On OpenHA-7B, Matched Auth FT solved 12 of 27 worlds (Combat 3/9, Mining 6/9, GUI 3/9; 18.6\% live overshoot reversal) and Matched CF-FT solved 21 of 27 (Combat 9/9, Mining 8/9, GUI 4/9; 58.4\% live reversal; $p{=}0.0117$). In the earlier two-stage OpenHA-7B sequence, completion rose from 6 of 27 (Stage-I Std-FT) to 13 of 27 (Stage-I CF-FT) and 20 of 27 (CF-FT+Onset; $99.5\%$ offline transition, $80.4\%$ continuation, $88.9\%$ HMean). On GameScaling-9B-S1, Matched CF-FT solved 20 of 27 worlds versus 19 of 27 for Matched Auth FT and halved accidental GUI menu closes.

\section{Outcome GRPO Confirmation Rule and High-Dose Run}
\label{app:grpo}

World Set B comprises 27 held-out worlds disjoint from World Set A and from GRPO's 12 training worlds. Stage-I Std-FT and Outcome GRPO were evaluated across three seeds ($81$ rollouts each), CF-FT+Onset and CF-FT+Onset$\to$GRPO across two seeds ($54$ rollouts each), and Stage-I CF-FT on one descriptive seed ($27$ rollouts). Before analyzing these 297 rollouts, we prespecified a dual-test confirmation rule requiring $p < 0.05$ on both the 54-versus-54 shared-seed subset (Test~A) and the full-sample save-stratified permutation test (Test~B). Comparing CF-FT+Onset ($40/54 = 74.1\%$) against Outcome GRPO ($44/81 = 54.3\%$) passed Test~B ($+19.8$~pp, $p{=}0.0159$) but missed Test~A ($+14.8$~pp, $p{=}0.114$; Table~\ref{tab:app_gates}), so all World Set B comparisons are treated as exploratory.

In our main 12-world GRPO run, within-group action-rate differences in Table~\ref{tab:grpo}A compare trajectories within mixed groups ($10$ mixed groups and $429$ selected overshoot turns for mining camera reversal; $444$ selected turns for sustained attack), whereas Decision-Token KL ($0.0058$ nats vs.\ $0.753$ nats under Stage-I CF-FT) is evaluated on the $60$ visited RL overshoot turns. A higher-dose GRPO run (increasing both learning rate $6\times$ and KL penalty settings; run log \texttt{EXP-20261121-01}) raised turn-magnitude KL to $0.63\times$ of Stage-I CF-FT while leaving visited turn-sign KL at $0.047$ nats ($0.062\times$ raw ratio; $0.11\times$ carrier-calibrated ratio; Table~\ref{tab:app_gates}).

\section{Menu-History Exposure Manipulation}
\label{app:gui_exp}

Across 12 crafting worlds, we held environment seeds, binary terminal rewards, and the 192-rollout PPO budget fixed while varying whether prior \texttt{[W, W, E]} walking-and-interact actions remained in the prompt at menu entry. The exposed run observed 96 menu-entry turns per iteration (48 total optimizer steps, bracketed against two unexposed control checkpoints at 32 and 68 steps with $0/3{,}264$ exposed turns). Within mixed groups, failed trajectories immediately reclosed the menu 83.3~pp more often than successful trajectories in Iteration~1 ($9$ mixed groups, 95\% CI $[70.4, 96.3]$) and 55.6~pp more often in Iteration~2 ($15$ mixed groups, $[37.8, 73.3]$). On eight held-out worlds ($32$ rollouts per arm), the exposed policy reduced immediate $t{=}0$ menu re-closes from $25/32$ ($78.1\%$) to $12/32$ ($37.5\%$, $p{=}0.00154$), while multi-step $2{\times}2$ crafting completion was $9/32$ ($28.1\%$) versus $5/32$ ($15.6\%$, $p{=}0.318$; CF-FT+Onset completed $19/32 = 59.4\%$).

\begin{table*}[t!]
\centering
\resizebox{0.96\textwidth}{!}{%
\small
\setlength{\tabcolsep}{4.8pt}
\begin{tabular}{lccccc}
\toprule
\textbf{GameScaling-2B Policy ($H$)} & \textbf{Kills (Center / Line)} & \textbf{Survival} & \textbf{Empty-Air $/1\text{k}$ Steps} & \textbf{Overshoot Rev.\ / Wrong / Stall} \\
\midrule
Pretrained Base ($H{=}20$) & $8.8 \;/\; 19.0$ & $26.3\text{ s}$ & $71.5$ & $39.1\% \;/\; 47.7\% \;/\; 13.2\%$ \\
Pretrained Base ($H{=}0$) & $9.3 \;/\; 21.0$ & $32.2\text{ s}$ & $47.8$ & $32.7\% \;/\; 5.8\% \;/\; 61.5\%$ \\
Minecraft Auth FT ($H{=}20$) & $16.3 \;/\; 29.0$ & $31.8\text{ s}$ & $61.1$ & $70.9\% \;/\; 24.1\% \;/\; 5.0\%$ \\
Minecraft CF-FT ($H{=}20$) & $20.3 \;/\; 30.3$ & $40.8\text{ s}$ & $1.6$ & $73.8\% \;/\; 26.2\% \;/\; 0.0\%$ \\
\midrule
Doom Auth $\times$ FullMask ($H{=}20$) & $10.0 \;/\; 20.0$ & $29.2\text{ s}$ & $199.6$ & $23.7\% \;/\; 37.3\% \;/\; 39.0\%$ \\
Doom CF $\times$ FullMask ($H{=}20$) & $9.8 \;/\; 18.0$ & $32.0\text{ s}$ & $153.2$ & $1.7\% \;/\; 61.7\% \;/\; 36.7\%$ \\
Doom Auth $\times$ ChanMask ($H{=}20$) & $9.5 \;/\; 30.8$ & $31.3\text{ s}$ & $178.2$ & $41.3\% \;/\; 46.0\% \;/\; 12.7\%$ \\
Doom CF $\times$ ChanMask ($H{=}20$) & $8.5 \;/\; 27.5$ & $28.3\text{ s}$ & $116.3$ & $37.8\% \;/\; 44.4\% \;/\; 17.8\%$ \\
\bottomrule
\end{tabular}%
}
\caption{\textbf{Additional Closed-Loop ViZDoom Telemetry} complementing Table~\ref{tab:vizdoom} across all 8 episodes per arm.}
\label{tab:app_vzd_full}
\end{table*}

\section{ViZDoom Telemetry and Zero-Opportunity Sensitivity}
\label{app:vizdoom}

\paragraph{Telemetry Definitions and Per-Arena Breakdown.}
Closed-loop ViZDoom 1.2.4 runs four episodes per arm on 52-ammo \emph{Defend the Center} and four on infinite-ammo \emph{Defend the Line} at 35 engine tics/s (survival time equals $\text{mean\_tics\_survived}/35\text{ s}$). An \emph{empty-air opportunity} occurs when at least 2 of the preceding 3 decision steps attacked and no living enemy bounding box lies within $\pm 85\text{ px}$ horizontally of the crosshair; an \emph{overshoot opportunity} occurs when an enemy leaves that aiming band during an active camera sweep. Table~\ref{tab:vizdoom} reports pooled $\sum\text{kills}/\sum\text{attack\_steps}$ alongside episode-level sign tests because single-episode ratios can encounter zero denominators on early deaths (on \emph{Line} episode~1, \texttt{seed=20269713}, Pretrained Base $H{=}20$ recorded 5 kills from monster infighting/environment with 0 attack steps in 555 tics). In the transfer runs, \emph{Center} episode~1 used \texttt{seed=20269497} on Minecraft CF-FT and \texttt{seed=20268919} on Minecraft Auth FT (and \emph{Line} episode~1 used \texttt{seed=20269713} on Base $H{=}20$ vs.\ \texttt{seed=20269028} on CF-FT), leaving 7 exact map--seed pairs between Auth FT and CF-FT (empty-air counts on those 7 shared pairs: $69/125$ vs.\ $3/48$). Table~\ref{tab:app_vzd_full} reports the per-arena kills, survival times, per-1,000-step empty-air rates, and reversal/wrong-way/stall splits across all eight arms.

\paragraph{Zero-Opportunity Sensitivity in the Doom $2{\times}2$.}
The 32 episodes of our Doom-trained $2{\times}2$ (trained on 180 clips from map-disjoint scenarios \texttt{battle1} and \texttt{battle2}; 25,972 tail tokens, 21,512 supervised under ChanMask) form eight identical \texttt{(map, seed)} quadruples. Three episodes encountered zero overshoot opportunities and are coded as $0$ reversal in the primary 8-pair means. Table~\ref{tab:app_vzd_sens} compares all eight pairs against the active subset where every arm in the contrast observed at least one opportunity (5 pairs have opportunities across all four cells simultaneously).

\begin{table}[ht!]
\centering
\resizebox{\columnwidth}{!}{%
\footnotesize
\setlength{\tabcolsep}{3.4pt}
\begin{tabular}{lccc}
\toprule
\textbf{Paired $2{\times}2$ Contrast} & \textbf{All 8 Pairs} & \textbf{Eligible Pairs} & \textbf{Active Subset} \\
\midrule
CF: Chan $-$ Full (raw rev.) & $+38.8\text{ pp}$ ($p{=}0.0156$) & $7$ & $+30.1\text{ pp}$ ($p{=}0.0313$) \\
CF: Chan $-$ Full (net rev.) & $+50.3\text{ pp}$ ($p{=}0.0234$) & $7$ & $+43.2\text{ pp}$ ($p{=}0.0469$) \\
Full: CF $-$ Auth (net rev.) & $-32.7\text{ pp}$ ($p{=}0.0469$) & $5$ & $-34.0\text{ pp}$ ($p{=}0.188$) \\
$2{\times}2$ Net interaction & $+28.5\text{ pp}$ ($p{=}0.156$) & $5$ & $+12.6\text{ pp}$ ($p{=}0.688$) \\
Chan: CF $-$ Auth (empty-air) & $-19.2\text{ pp}$ ($p{=}0.00781$) & $8$ & $-19.2\text{ pp}$ ($p{=}0.00781$) \\
\bottomrule
\end{tabular}%
}
\caption{\textbf{ViZDoom $2{\times}2$ Sensitivity to Zero-Opportunity Episodes} (two-sided exact sign-flip $p$-values).}
\label{tab:app_vzd_sens}
\end{table}

\end{document}